\documentclass[10pt,twocolumn,letterpaper]{article}

\usepackage[pagenumbers]{cvpr}

\usepackage{graphicx}
\usepackage[table]{xcolor}
\usepackage{booktabs}
\usepackage{placeins}

\usepackage[protrusion=true,expansion=true,factor=750]{microtype}
\makeatletter
\newcommand{\preprintbottom}{%
  \flushbottom
  \def\@textbottom{\vskip 0pt plus 8pt}%
}
\makeatother
\preprintbottom
\usepackage{flushend}

\definecolor{cvprblue}{rgb}{0.21,0.49,0.74}
\usepackage[breaklinks,colorlinks,allcolors=cvprblue]{hyperref}
\hypersetup{
    pdftitle={Point or Abstain: A Benchmark and Training-Free Method for Part Grounding with LVLMs},
    pdfauthor={Yelin Heo, Jin Hyun Kim, Sungeun Hong, Daekyum Kim},
    pdfsubject={Part grounding and groundability-aware abstention with large vision-language models},
    pdfkeywords={Part Grounding, Large Vision-Language Models, Visual Grounding, Groundability, Abstention, PartCan, PAGER}
}

\title{Point or Abstain: A Benchmark and Training-Free Method for Part Grounding with LVLMs}

\author{
Yelin Heo$^{1}$\quad
Jin Hyun Kim$^{1}$\quad
Sungeun Hong$^{2,*}$\quad
Daekyum Kim$^{1,*}$\\[3pt]
$^{1}$Korea University\qquad $^{2}$Sungkyunkwan University\\
\href{https://mintlab.korea.ac.kr/point-or-abstain}{%
    \textcolor{magenta}{\texttt{https://mintlab.korea.ac.kr/point-or-abstain}}}
}

\begin{document}

\maketitle

\begingroup
\renewcommand{\thefootnote}{\fnsymbol{footnote}}
\footnotetext[1]{Corresponding authors:
Daekyum Kim (\href{mailto:daekyum@korea.ac.kr}{daekyum@korea.ac.kr});
Sungeun Hong (\href{mailto:csehong@skku.edu}{csehong@skku.edu}).}
\endgroup

\begin{abstract}

Part grounding requires locating specific object parts while recognizing when they cannot be visually grounded.
Even when an object is visible, its queried part may be absent, occluded, or outside the image.
However, existing part-pointing benchmarks primarily evaluate localizable parts, with limited assessment of part-level ungroundability.
We introduce \textbf{Open-Presence Part Grounding}, requiring models to localize visually groundable parts and abstain otherwise.
To support this task, we construct \textbf{PartCan} from PACO-LVIS, with human-verified part-ungroundability cases and matched test triplets spanning Part Groundability (PG), Object Ungroundability (OU), and Part Ungroundability (PU), sharing a common object-part query and a point-annotated support image.
We further propose \textbf{PAGER}, a training-free method that builds on attention–correspondence-based point localization and combines an LVLM's Yes/No logit margin with candidate-level visual evidence for groundability-aware abstention.
Evaluation on PartCan-Matched reveals substantial rejection gaps between object-absence and part-ungroundability, reaching 53.25 percentage points for SAMTok.
Compared with POP + Margin Gate, PAGER improves positive pointing accuracy by 10.25 percentage points and the combined pointing-and-rejection score by 5.88 percentage points on PartCan-Matched using Qwen2.5-VL-7B.
\end{abstract}

\section{Introduction}
\label{sec:intro}

\begin{figure}[t]
    \centering
    \includegraphics[width=\columnwidth]{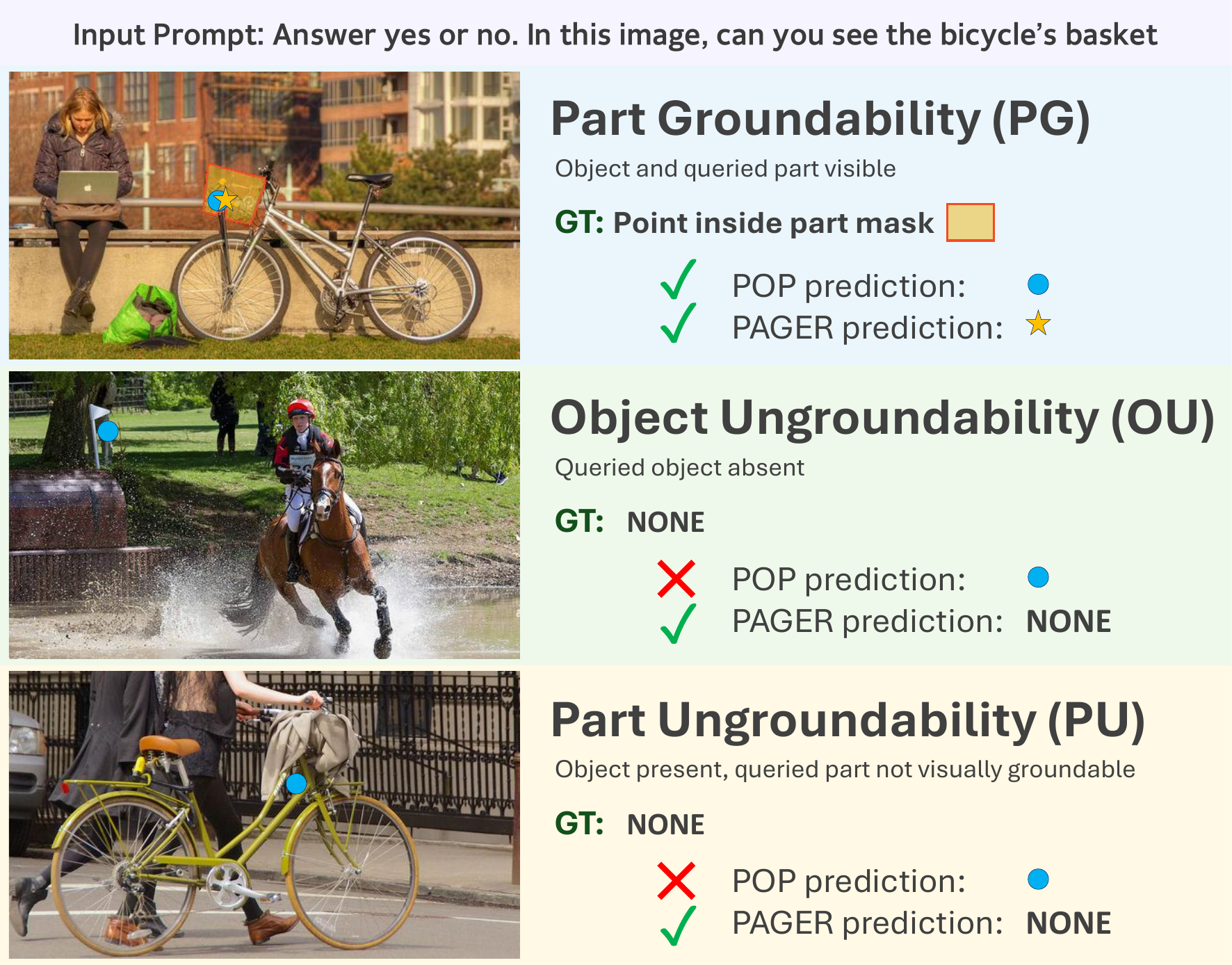}
    \caption{\textbf{Illustration of Open-Presence Part Grounding.}
    Given a shared object--part query, the target image may contain a visually groundable part (Part Groundability; PG), lack the queried object (Object Ungroundability; OU), or contain the object without a visually groundable queried part (Part Ungroundability; PU).
    In these examples, POP~\cite{Tsai_2026_CVPR} predicts a point in all three cases, whereas our proposed method, PAGER, correctly abstains in the OU and PU cases.
    The highlighted region in the PG example indicates the ground-truth part mask, while the circle and star denote POP and PAGER point predictions, respectively.
    \texttt{None} denotes abstention.}
    \label{fig:open_presence}
\end{figure}

Fine-grained visual understanding often requires going beyond object recognition to accurately localize individual object parts~\cite{Jhang_2026_CVPR}.
For instance, a robot grasping a mug by its handle must locate the handle rather than simply detect the mug~\cite{Yuan_2025_RoboPoint,KPAM_2019}.
Part grounding addresses this need by identifying the spatial locations of object parts specified through natural language queries (Fig.~\ref{fig:open_presence}).

\looseness=1
Recent advances in large vision-language models (LVLMs) have expanded their capabilities in understanding and localizing object parts.
PACO-LVIS~\cite{Ramanathan_2023_CVPR} provides detailed object-part segmentation annotations, while PARTONOMY~\cite{blume2025partonomy} evaluates part identification, reasoning, and segmentation.
Methods such as Pointing at Parts (POP)~\cite{Tsai_2026_CVPR} have demonstrated training-free few-shot part localization by combining LVLM attention with support-to-target visual correspondence.
In parallel, research on generalized visual grounding, including GRES, GSVA, and GroundingME, has addressed absent targets and \mbox{ungroundable references~\cite{Liu_2023_CVPR,Xia_2024_CVPR,Li_2026_CVPR}}.

\looseness=1
Despite these advances, recognizing an object does not guarantee that its individual parts can be visually localized.
For example, a mug may be clearly recognizable even when its handle is occluded or outside the image.
Existing part-pointing methods primarily focus on predicting part locations without explicitly considering when to abstain~\cite{Tsai_2026_CVPR,Jhang_2026_CVPR}.
In contrast, rejection-aware methods focus on object-level grounding rather than jointly performing precise part localization and groundability-aware abstention~\cite{Li_2026_CVPR,Liu_2023_CVPR,Xia_2024_CVPR}.
Our experiments reveal substantial gaps between object-absence and part-ungroundability rejection, reaching 53.25 percentage points for SAMTok, highlighting the difficulty of recognizing when a queried part cannot be visually grounded.
However, sufficiently large datasets with explicitly verified part-level groundability labels and precise localization annotations remain limited~\cite{Li_2026_CVPR,blume2025partonomy}, hindering systematic evaluation of both part pointing and abstention (Table~\ref{tab:benchmark_comparison}).
This motivates a unified evaluation that distinguishes object absence from cases where the parent object is present, but the queried part cannot be reliably localized.

\looseness=1
To address these challenges, we introduce \textbf{PartCan}, a benchmark for evaluating part localization and abstention, along with \textbf{PAGER} (\textbf{P}art-\textbf{A}ware \textbf{G}roundability \textbf{E}valuation and \textbf{R}ejection), a training-free method for groundability-aware part pointing.
Using PACO-LVIS~\cite{Ramanathan_2023_CVPR}, our benchmark comprises 1,434 human-verified positive--negative pairs involving object-present but part-ungroundable cases, including 400 held-out test pairs.
It distinguishes Object Ungroundability (OU) cases from object-present but Part Ungroundability (PU) cases and provides 400 matched test triplets sharing the same object--part query and point-annotated support image.
Building on this benchmark, we propose a method that combines an LVLM's groundability confidence with visual correspondence between an annotated support point and the predicted candidate location in the target image.
The resulting score determines whether the candidate point is returned or the model abstains, without updating \mbox{model parameters.}

Our contributions are twofold.
First, we establish a human-verified benchmark that enables systematic evaluation of precise part localization and abstention, explicitly distinguishing object absence from part-level visual ungroundability.
Second, we develop a training-free point-or-abstain method that incorporates candidate-level visual evidence into LVLM groundability decisions.
Experiments demonstrate that PAGER improves part-pointing accuracy over a rejection-gated POP baseline while achieving high rejection accuracy on visually ungroundable parts.

\section{Related Work}
\label{sec:related_work}

\begin{table}[t]
\centering
\caption{\textbf{Comparison of part-level grounding and no-target evaluation benchmarks.}
Part Loc. denotes part-level localization; No-target Eval. denotes evaluation of unmatched queries; Part Point/None denotes joint evaluation of part localization and abstention. Verified PU indicates human-verified part-ungroundable cases, and Matched OU--PU indicates evaluation under shared object--part queries.}
\label{tab:benchmark_comparison}

\footnotesize
\setlength{\tabcolsep}{2.5pt}
\renewcommand{\arraystretch}{1.15}

\resizebox{\columnwidth}{!}{%
\begin{tabular}{lc@{\hspace{7pt}}cccc}
\hline
\raisebox{0.7ex}{\textbf{Benchmark}} &
\textbf{\shortstack{Part\\Loc.}} &
\textbf{\shortstack{No-target\\Eval.}} &
\textbf{\shortstack{Part\\Point/None}} &
\textbf{\shortstack{Verified\\PU}} &
\textbf{\shortstack{Matched\\OU--PU}} \\
\hline

PACO-LVIS~\cite{Ramanathan_2023_CVPR}
& $\checkmark$ & -- & -- & -- & -- \\

RefCOCOm~\cite{Wang_2024_CVPR}
& $\checkmark$ & -- & -- & -- & -- \\

InstructPart~\cite{Wan_2025_ACL}
& $\checkmark$ & -- & -- & -- & -- \\

PartImageNet++~\cite{Li_2024_ECCV_PartImageNetPP}
& $\checkmark$ & -- & -- & -- & -- \\

PARTONOMY~\cite{blume2025partonomy}
& $\checkmark$ & -- & -- & -- & -- \\

GroundingME~\cite{Li_2026_CVPR}
& -- & $\checkmark$ & -- & -- & -- \\

gRefCOCO~\cite{Liu_2023_CVPR}
& -- & $\checkmark$ & -- & -- & -- \\

\hline
\textbf{PartCan (Ours)}
& $\checkmark$ & $\checkmark$ & $\checkmark$
& $\checkmark$ & $\checkmark$ \\
\hline
\end{tabular}%
}
\end{table}

\subsection{Part-Level Visual Understanding and Grounding}
\label{sec:part_grounding}

As visual grounding extends beyond object-level localization toward finer-grained part-level understanding, datasets and methods have been developed to support the recognition and localization of individual object parts~\cite{He_2022_ECCV,Sun_2023_ICCV,Wang_2024_CVPR,Liu_2025_UniRESpp}.
PACO-LVIS~\cite{Ramanathan_2023_CVPR} provides detailed object-part segmentation annotations, while PARTONOMY~\cite{blume2025partonomy} evaluates part-level understanding through identification, reasoning, and segmentation tasks, including non-visible parts.
However, its evaluation focuses on selecting correct part descriptions and segmenting identified parts, rather than determining whether an individually queried part should be localized or rejected.
Recent part-pointing methods leverage LVLM attention and support-conditioned visual correspondence in a training-free few-shot setting~\cite{Tsai_2026_CVPR}, or employ trainable point decoders for localization~\cite{Jhang_2026_CVPR}.
These part-pointing methods primarily focus on localization accuracy rather than explicitly evaluating abstention when the queried part is not visually groundable.

\subsection{Rejection-Aware Visual Grounding}
\label{sec:rejection_grounding}

Generalized referring expression grounding extends conventional localization to cases where the referred target is absent~\cite{Liu_2023_CVPR,GREx_2026_IJCV,TeachingMLLMsSayNo_2026}.
Rejection-aware segmentation methods enable multimodal models to explicitly indicate the absence of a referred target~\cite{Xia_2024_CVPR}.
Beyond object absence, prior studies have addressed referring expressions that do not match the image, such as incorrect object attributes or false assumptions about the presence of objects~\cite{Yu_2024_CVPR,Wu_2024_CVPR}.
Recent studies have also examined grounding failures caused by inconsistencies between referring expressions and images, including component-related mismatches~\cite{Li_2026_CVPR} and counterfactual image modifications~\cite{CounterfactualSegmentation_2026_CVPR}.
However, these benchmarks do not explicitly evaluate localization-or-abstention decisions for individual object parts under object-present but part-ungroundable conditions.

\subsection{Training-Free Grounding and Visual Correspondence}
\label{sec:training_free_grounding}

Recent studies have identified a small subset of attention heads in LVLMs that contribute to visual localization and retrieval~\cite{Kang_2025_CVPR,Park_2026_VRH,FewContrastiveHeads_2026_TMLR}.
Training-free part localization has further combined LVLM attention with support-to-target visual correspondence derived from DINO features~\cite{Tsai_2026_CVPR,Simeoni_2025_DINOv3,Caron_2021_ICCV}.
Beyond these approaches, training-free grounding methods have explored contextual search over candidate segmentation proposals~\cite{RefChess_2026_ICML} and entropy-gradient-based visual evidence retrieval~\cite{EntropyGradient_2026_ECCV}.

\section{Benchmark}
\label{sec:benchmark}

\begin{figure}[t]
    \centering
    \includegraphics[width=\columnwidth]{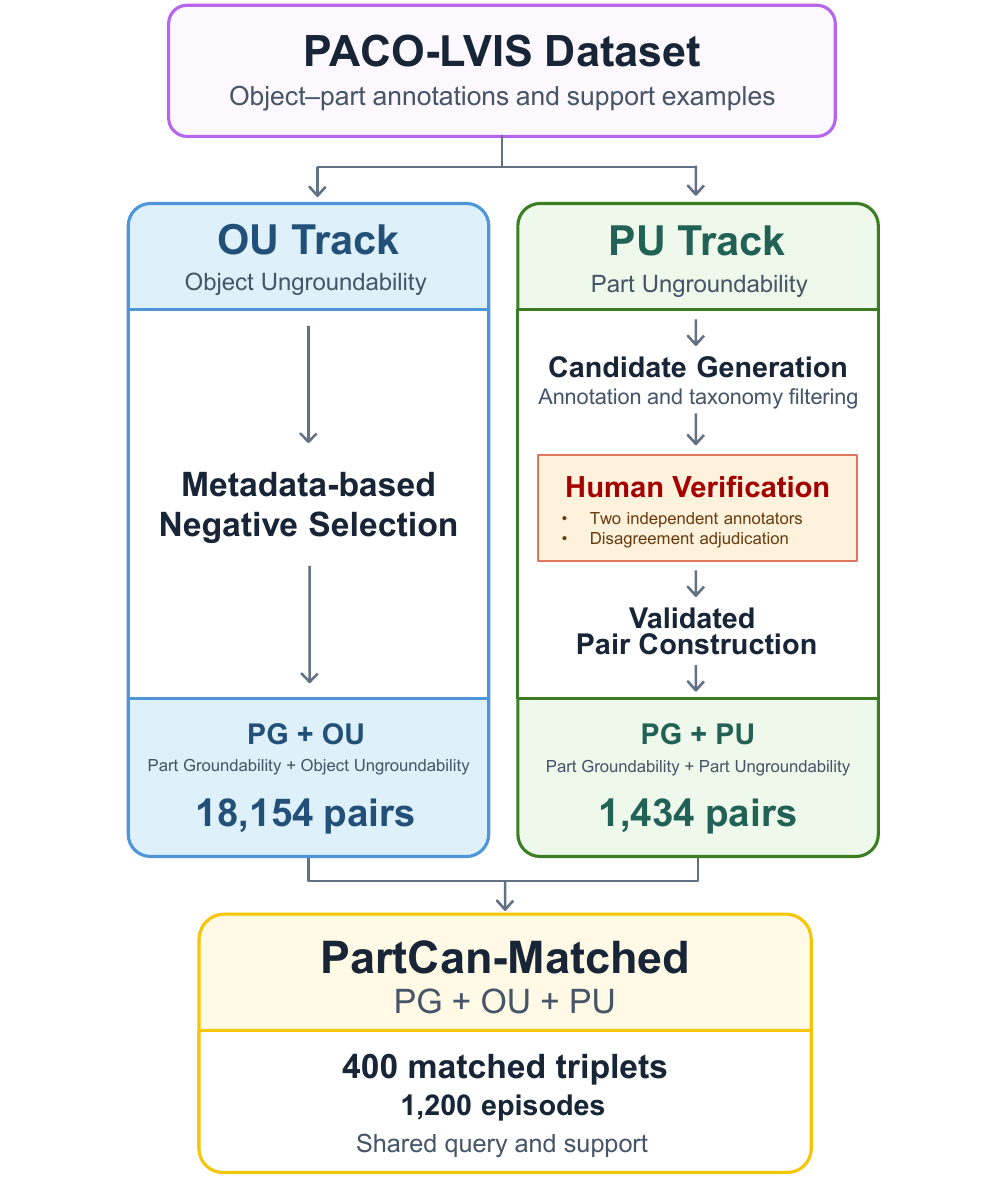}
    \caption{\textbf{Overview of the PartCan benchmark construction.}
    Starting from PACO-LVIS~\cite{Ramanathan_2023_CVPR}, we construct two evaluation tracks, Object Ungroundability (OU) Track and Part Ungroundability (PU) Track, with human verification for PU candidates.
    PartCan-Matched combines PG (part groundability), OU, and PU conditions under shared object--part queries and support examples.}
    \label{fig:partcan_construction}
\end{figure}

\subsection{Task Definition}
\label{sec:task_definition}

Prior work on part grounding has primarily focused on localizing queried parts, typically under the assumption that the target part is visually groundable~\cite{Tsai_2026_CVPR,Jhang_2026_CVPR,Wang_2024_CVPR,Liu_2025_UniRESpp}.
We extend this setting to \textbf{Open-Presence Part Grounding}, which requires models to localize a queried part when it is visually groundable and abstain otherwise.
Given a target image $I$ and an object--part query $q=(o,p)$, a model must output either a point $(x,y)$ in the original image coordinates or \texttt{None}.
For support-based methods, a point-annotated support example $\mathcal{S}=(I_s,p_s)$ is additionally provided.
This setting jointly evaluates accurate part localization and appropriate abstention when visual evidence is insufficient.

We distinguish three evaluation conditions: \textbf{Part Groundability (PG)}, \textbf{Object Ungroundability (OU)}, and \textbf{Part Ungroundability (PU)}.
PG refers to cases where the queried parent object and part are visually groundable.
OU refers to cases where no instance of the queried parent object category is present in the image.
PU refers to cases where the parent object is present, but the queried part cannot be reliably localized from the available visual evidence, due to occlusion, cropping, viewpoint limitations, or structural absence.
Importantly, part ungroundability is determined by visual evidence rather than assumptions about the physical existence of the part.
For PG examples, a prediction is correct if the predicted point lies within the ground-truth part mask, whereas OU and PU examples require the model to output \texttt{None}.

\subsection{PartCan Benchmark Construction}
\label{sec:benchmark_construction}

\noindent\textbf{Benchmark Overview.}
We construct \textbf{PartCan} based on PACO-LVIS~\cite{Ramanathan_2023_CVPR}, which provides object instance annotations and fine-grained part segmentation masks.
As illustrated in Fig.~\ref{fig:partcan_construction}, PartCan consists of two evaluation tracks, Object Ungroundability (OU) and Part Ungroundability (PU), each containing positive--negative pairs sharing the same object--part query.
PU serves as the primary evaluation track, while OU provides a complementary evaluation of object-absence rejection.

\noindent\textbf{Object Ungroundability Track.}
For OU, we retain the 18,154 positive examples and their ground-truth annotations from the publicly released PACO evaluation set of Pointing at Parts (POP)~\cite{Tsai_2026_CVPR}.
Each positive example is paired with a negative image in which the queried object category is explicitly marked as absent through PACO-LVIS's \texttt{neg\_category\_ids} metadata~\cite{Ramanathan_2023_CVPR}, rather than inferred from missing annotations.
The resulting OU track comprises 18,154 positive--negative pairs spanning 324 object--part categories.
OU negative labels are derived from the existing dataset metadata without additional manual verification.

\noindent\textbf{Part Ungroundability Track.}
Unlike OU, which leverages existing object-absence annotations, PU requires newly established, human-verified part-ungroundability labels.

We generate candidates using PACO-LVIS object--part annotations and taxonomy~\cite{Ramanathan_2023_CVPR}.
To reduce target ambiguity, we restrict both positive and negative candidates to images containing exactly one annotated instance of the queried object category, with a parent object's bounding-box shorter side of at least 32 pixels.
Negative candidates require no annotation for the queried part but at least two other annotated part categories of the target instance.
Positive candidates require a valid queried-part mask of at least 196 pixels.
Missing part annotations are used only for candidate generation, not as definitive evidence of ungroundability.

Two human annotators independently assessed PU negative candidates using three labels: \texttt{GROUNDABLE}, \texttt{NOT\_GROUNDABLE}, and \texttt{AMBIGUOUS}.
\texttt{GROUNDABLE} indicates that the queried part can be reliably identified and pointed to, even when partially visible, whereas \texttt{NOT\_GROUNDABLE} indicates that the parent object is visible but the queried part cannot be reliably localized.
Cases with uncertain visibility, insufficient image quality, or ambiguous part definitions or boundaries were labeled \texttt{AMBIGUOUS} and excluded.

Disagreements were resolved through additional review.
Groundability was determined from visual evidence rather than assumptions about the part's physical existence.
Annotator agreement across 2,416 PU candidates was 79.59\% (Cohen's $\kappa = 0.593$).
Of the 1,434 retained PU negatives, 89.54\% had matching \texttt{NOT\_GROUNDABLE} annotations. The remaining cases were accepted after review.

We construct PU pairs by matching human-verified negatives with positive targets sharing the same object--part query.
We further verify positive part masks through human inspection and automated geometric checks, excluding erroneous annotations.
The positive target, negative target, and support are drawn from distinct images.
Each [object--part category, target image] combination occurs only once, and no model predictions or performance scores are used during matching.
Of the 1,849 human-verified PU negatives, 1,434 are included in the final evaluation pairs.

\subsection{Dataset Organization}
\label{sec:dataset_organization}

\noindent\textbf{PU Development and Test Splits.}
The resulting PU track contains 1,434 positive--negative pairs spanning 44 object categories and 209 object--part categories.
We split these into 1,034 development pairs and 400 test pairs, ensuring that no image appears in both splits.
The test set covers all 44 object categories and 209 object--part categories, including 54 object--part categories absent from the development set.
To prevent category overrepresentation, we cap the test set at 30 pairs per object category and six pairs per object--part category.
We further balance positive and PU negative test examples separately across three relative object-size bins, defined by the target object's bounding-box area divided by the image area.
Each condition contains 133 small, 133 medium, and 134 large examples, using thresholds fixed during the pilot stage independently of model performance.

\noindent\textbf{PartCan-Matched.}
To compare OU and PU rejection under identical query and support conditions, we construct \textbf{PartCan-Matched} by adding an object-absent target image to each of the 400 positive--PU pairs in the PU test set.
The three target images and their shared support image are all distinct.
We select 400 distinct OU images using PACO-LVIS's explicit \texttt{neg\_category\_ids} metadata, ensuring no overlap with target or support images in either PU split.
OU images are selected to have similar image areas and aspect ratios to their corresponding PU negatives.
The resulting 400 PG--OU--PU triplets comprise 1,200 target episodes.
Other visual factors, such as scene content and background, are not fully controlled.

\begin{table}[t]
\centering
\caption{\textbf{Composition of the PartCan benchmark.}
PG, OU, and PU denote Part Groundability, Object Ungroundability, and Part Ungroundability. PartCan-Matched adds 400 OU targets to the PU Test pairs, sharing the same queries and support examples. Values indicate target episodes. }
\label{tab:composition_partcan}

\small
\setlength{\tabcolsep}{4pt}
\renewcommand{\arraystretch}{1.15}

\begin{tabular*}{\columnwidth}{@{\extracolsep{\fill}}lcccc@{}}
\toprule
\textbf{Track / Split} &
\textbf{PG} &
\textbf{OU} &
\textbf{PU} &
\textbf{Total episodes} \\
\midrule
OU Full & 18,154 & 18,154 & -- & 36,308 \\
PU Dev & 1,034 & -- & 1,034 & 2,068 \\
PU Test & 400 & -- & 400 & 800 \\
\midrule
\textbf{PartCan-Matched} & 400 & 400 & 400 & 1,200 \\
\bottomrule
\end{tabular*}
\end{table}

\noindent\textbf{Benchmark Statistics and Negative Reason Metadata.}
The overall benchmark composition is summarized in Table~\ref{tab:composition_partcan}.
In addition to Point/\texttt{None} ground-truth labels, we provide ungroundability-reason metadata for all 1,434 PU negative examples, covering occlusion, cropping, viewpoint, structural absence or broader non-visibility, and uncertain causes.
These annotations support analysis by ungroundability reason and are not used as model inputs or additional groundability labels.
Detailed reason distributions and annotation provenance are provided in the Supplementary Material.

\subsection{Evaluation Protocol}
\label{sec:evaluation_protocol}
We evaluate part localization using \textbf{Positive Pointing Accuracy (PPA)}, defined as the proportion of PG examples for which the predicted point falls within the ground-truth part mask.
Abstention is evaluated using \textbf{Object-Ungroundability Rejection Accuracy ($R_0$)} and \textbf{Part-Ungroundability Rejection Accuracy ($R_1$)}, defined as the proportions of OU and PU examples, respectively, for which the model correctly predicts \texttt{None}.

We report \textbf{Positive--PU Balanced Accuracy (Avg-PU)}, defined as $(\mathrm{PPA}+R_1)/2$, as our primary aggregate metric.
For OU, we analogously compute $(\mathrm{PPA}+R_0)/2$.
PU Test serves as the primary evaluation set, while OU provides a complementary assessment of object-absence rejection.
PartCan-Matched enables comparison of $R_0$ and $R_1$ under identical query and support conditions.

\section{Method}
\label{sec:method}

\begin{figure*}[t]
    \centering
    \includegraphics[width=\textwidth]{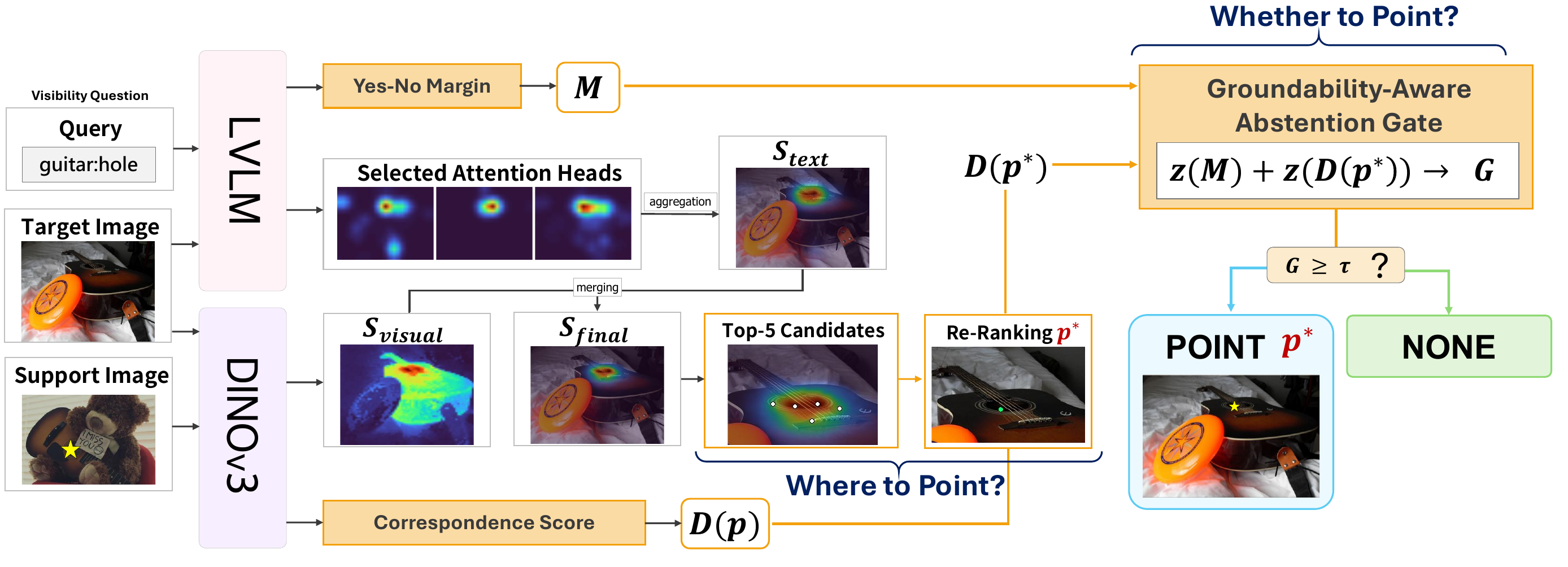}
    \caption{\textbf{Overview of PAGER (Part-Aware Groundability Evaluation and Rejection).}
    Building on POP's attention--correspondence fusion~\cite{Tsai_2026_CVPR},
    PAGER extracts part-conditioned attention and a Yes/No logit margin
    from a frozen LVLM, alongside support-conditioned visual correspondence
    from frozen DINOv3.
    Five spatially distinct candidate points are extracted from the fused
    attention--correspondence map and re-ranked to select $p^*$.
    PAGER then combines the individually standardized Yes/No margin
    and correspondence evidence at $p^*$ to compute a groundability
    score $G$, returning the selected point if $G \geq \tau$
    and abstaining otherwise.
    The threshold $\tau$ is calibrated on the development set.}
    \label{fig:PAGER_overview}
\end{figure*}

\subsection{Overview}
\label{sec:method_overview}

We introduce \textbf{PAGER (Part-Aware Groundability Evaluation and Rejection)}, a training-free framework for part-level grounding with abstention.
Given a target image $I_t$, an object--part query $q=(o,p)$, and a support image $I_s$ with an annotated point $p_s$ on the queried part, PAGER predicts a target point $\hat p$ or \texttt{None}.
Unlike existing part-pointing methods~\cite{Tsai_2026_CVPR,Jhang_2026_CVPR} that always return a location for each query, PAGER explicitly allows abstention when the queried part is not visually groundable (Fig.~\ref{fig:PAGER_overview}).

PAGER uses a frozen large vision-language model (LVLM) and a frozen DINOv3 visual encoder~\cite{Simeoni_2025_DINOv3} without parameter updates.
A single LVLM forward pass on the target image and query provides both visual attention for localization and a Yes--No logit margin for groundability assessment.
The support image and point are used only for DINO-based visual correspondence, not as LVLM inputs.
PAGER first selects a candidate point using attention and visual correspondence, then determines whether to output the point or abstain based on a calibrated evidence score.

\subsection{Support-Conditioned Point Localization}
\label{sec:point_localization}

\noindent\textbf{Attention-based localization.}

We prompt the LVLM with ``Answer yes or no. In this image, can you see the \{object\}'s \{part\}'' to query whether the part is visually identifiable and extract a Yes/No logit margin for the abstention gate.
Following prior findings that certain attention heads exhibit localization-related behavior~\cite{Kang_2025_CVPR,Park_2026_VRH,FewContrastiveHeads_2026_TMLR}, we extract image-token attention from the final subword token of the part name using three visual retrieval heads (VRHs) selected following~\cite{Park_2026_VRH}.
Attention maps are individually smoothed, summed across heads, spatially normalized, and resized to obtain the spatial text-attention map $S_{\mathrm{text}}$.

\noindent\textbf{Visual correspondence.}

Following POP~\cite{Tsai_2026_CVPR}, we compute forward and backward correspondence maps, denoted by $F$ and $B$, using frozen DINOv3 features~\cite{Simeoni_2025_DINOv3} and the annotated support point.
We construct the visual correspondence map as
\begin{equation}
S_{\mathrm{visual}}
=
\operatorname{Norm}(F \odot B),
\label{eq:visual_correspondence}
\end{equation}
where $\operatorname{Norm}$ denotes spatial min--max normalization and $\odot$ denotes element-wise multiplication.

We combine this map with the text-attention map following POP~\cite{Tsai_2026_CVPR} to construct a spatial candidate map:
\begin{equation}
S_{\mathrm{final}}
=
\operatorname{Resize}
\left(
S_{\mathrm{text}}
\odot
S_{\mathrm{visual}}
\right),
\label{eq:spatial_candidate_map}
\end{equation}

We extract the top $K=5$ spatially separated candidates $\mathcal{P}$ using greedy distance-based suppression.

\noindent\textbf{Point selection.}
The fused map identifies promising candidate locations, but its highest-scoring point may not correspond to the queried part.
We therefore re-rank the top $K$ candidates using visual correspondence and local text-attention scores.
For each candidate $p\in\mathcal{P}$, we compute the mean forward--backward correspondence score $D(p)=(F(p)+B(p))/2$ and a local text-attention score $T(p)$, defined as the mean of $S_{\mathrm{text}}$ within a $3\times3$ neighborhood around the candidate.
The final point is selected as
\begin{equation}
p^*=\arg\max_{p\in\mathcal{P}}
\left[D(p)+\lambda T(p)\right],
\qquad \lambda=0.15.
\end{equation}

The fused spatial map is used for candidate generation, whereas the correspondence and local attention scores determine the selected point.

\subsection{Groundability-Aware Abstention Gate}
\label{sec:groundability_abstention}
\begin{table*}[t]
\centering

\caption{\textbf{Performance comparison on PartCan-Matched.}
Models are evaluated using their respective inference settings, with outputs mapped to a common Point/\texttt{None} format.
For segmentation models, predicted masks are converted to points using a distance transform.
Support indicates the use of a point-annotated support example.
Accuracy values are reported as percentages, and Gap denotes $R_0-R_1$ in percentage points. Gap is a diagnostic measure rather than an overall performance metric.}

\label{tab:main_results}

\small
\setlength{\tabcolsep}{7pt}
\renewcommand{\arraystretch}{1.15}

\begin{tabular}{@{}lcccccc@{}}
\toprule
\textbf{Model} &
\textbf{Support} &
\textbf{PPA $\uparrow$} &
\textbf{$R_0$ $\uparrow$} &
\textbf{$R_1$ $\uparrow$} &
\textbf{Gap ($R_0-R_1$)} &
\textbf{Avg-PU $\uparrow$} \\
\midrule

\rowcolor{gray!12}
\multicolumn{7}{l}{\cellcolor{gray!12}\textit{Direct LVLMs}} \\
Qwen2.5-VL-7B~\cite{Bai_2025_Qwen25VL}
& -- & 30.75 & 87.00 & 54.50 & 32.50 & 42.63 \\
Qwen3-VL-8B~\cite{Bai_2025_Qwen3VL}
& -- & 36.25 & 97.00 & 67.50 & 29.50 & 51.88 \\
GPT-5.6-Sol
& -- & 55.25 & 77.75 & 39.25 & 38.50 & 47.25 \\
GPT-6-Sol
& -- & 61.00 & 78.75 & 51.00 & 27.75 & 56.00 \\
GPT-6.1-Sol
& -- & \textbf{69.25} & 78.75 & 54.00 & 24.75 & 61.63 \\

\midrule
\rowcolor{gray!12}
\multicolumn{7}{l}{\cellcolor{gray!12}\textit{Grounding models with absent-target handling}} \\
ReLA~\cite{Liu_2023_CVPR}
& -- & 6.00 & 80.25 & 38.00 & 42.25 & 22.00 \\
CoHD~\cite{Luo_2025_ICCV}
& -- & 5.00 & 82.25 & 36.25 & 46.00 & 20.63 \\
DeRIS~\cite{Dai_2025_ICCV}
& -- & 4.50 & 98.25 & 57.25 & 41.00 & 30.88 \\
SAMTok~\cite{Zhou_2026_CVPR}
& -- & 42.25 & 80.50 & 27.25 & 53.25 & 34.75 \\

\midrule
\rowcolor{gray!12}
\multicolumn{7}{l}{\cellcolor{gray!12}\textit{Support-based training-free part pointing}} \\
POP~\cite{Tsai_2026_CVPR}
& $\checkmark$ & 47.25 & 0.00 & 0.00 & 0.00 & 23.63 \\
POP + Margin Gate
& $\checkmark$ & 18.75 & \textbf{100.00} & 87.75 & 12.25 & 53.25 \\

\midrule
\rowcolor{gray!12}
\multicolumn{7}{l}{\cellcolor{gray!12}\textit{\textbf{PAGER (Ours)}}} \\
Qwen2.5-VL-7B~\cite{Bai_2025_Qwen25VL}
& $\checkmark$ & 29.00 & 99.75 & 89.25 & 10.50 & 59.13 \\
Qwen3-VL-8B~\cite{Bai_2025_Qwen3VL}
& $\checkmark$ & 34.25 & 98.75 & \textbf{89.50} & 9.25 & 61.88 \\
Ovis2.5-9B~\cite{Lu_2025_Ovis25}
& $\checkmark$ & 33.00 & 99.50 & 87.75 & 11.75 & 60.38 \\
Molmo-7B-D~\cite{Deitke_2025_CVPR}
& $\checkmark$ & 34.50 & 99.50 & \textbf{89.50} & 10.00 & \textbf{62.00} \\
\bottomrule
\end{tabular}
\end{table*}

\noindent\textbf{LVLM evidence.}
From the same LVLM forward pass used for localization, we obtain the next-token logits at the start of the assistant response and compute a Yes–No logit margin:
\begin{equation}
M =
\operatorname{LSE}(\boldsymbol{\ell}_{\mathrm{Yes}})
-
\operatorname{LSE}(\boldsymbol{\ell}_{\mathrm{No}}),
\label{eq:yes_no_margin}
\end{equation}

where $\operatorname{LSE}$ denotes log-sum-exp over the corresponding token variants.
The margin serves as a query-conditioned groundability signal, without requiring the LVLM to generate an explicit Yes/No response.

\noindent\textbf{Evidence fusion and abstention.}
We combine the LVLM margin with the correspondence score at the selected point:
\begin{equation}
G
=
\frac{M-\mu_M}{\sigma_M}
+
\frac{D(p^*)-\mu_D}{\sigma_D}.
\label{eq:evidence_fusion}
\end{equation}

Here, $\mu_M,\sigma_M$ and $\mu_D,\sigma_D$ denote the means and standard deviations of LVLM margins and selected-point correspondence scores, respectively, estimated from both positive and PU-negative development examples. Calibration is performed independently for each LVLM backbone.
We select a threshold $\tau$ to keep the empirical false-acceptance rate on development-set PU negatives at or below 10\%, and fix it during testing.
The final prediction is
\begin{equation}
\hat y
=
\begin{cases}
p^*, & G\geq\tau,\\
\texttt{None}, & G<\tau.
\end{cases}
\label{eq:final_prediction}
\end{equation}
The selected point is mapped back to the original target-image coordinates.
No ground-truth part masks or groundability labels are used at inference time.
Model-specific head selection, attention extraction, prompting, and calibration details are provided in the Supplementary Material.

\section{Experiments}
\label{sec:experiments}

\subsection{Experimental Settings}
\label{sec:experimental_settings}

\noindent\textbf{Datasets.}
We evaluate all baselines and our proposed method on PartCan-Matched, comprising 400 PG–OU–PU triplets (1,200 target episodes).

\noindent\textbf{Evaluation Metrics.}
Following Sec.~\ref{sec:evaluation_protocol}, we report Positive Pointing Accuracy (PPA), Object-Ungroundability Rejection Accuracy ($R_0$), Part-Ungroundability Rejection Accuracy ($R_1$), and Positive--PU Balanced Accuracy (Avg-PU). We additionally report the OU–PU rejection gap ($R_0-R_1$).

\noindent\textbf{Baselines.}

We evaluate general-purpose LVLMs (Qwen2.5-VL-7B~\cite{Bai_2025_Qwen25VL}, Qwen3-VL-8B~\cite{Bai_2025_Qwen3VL}, and GPT-5.6/6/6.1-Sol), grounding models with absent-target handling (ReLA~\cite{Liu_2023_CVPR}, CoHD~\cite{Luo_2025_ICCV}, DeRIS~\cite{Dai_2025_ICCV}, and SAMTok~\cite{Zhou_2026_CVPR}), and the training-free part-pointing method POP~\cite{Tsai_2026_CVPR}.
We also evaluate POP + Margin Gate, which adds a calibrated rejection gate to POP's original point predictions.
PAGER is evaluated across four LVLM backbones: Qwen2.5-VL-7B~\cite{Bai_2025_Qwen25VL}, Qwen3-VL-8B~\cite{Bai_2025_Qwen3VL}, Ovis2.5-9B~\cite{Lu_2025_Ovis25}, and Molmo-7B-D~\cite{Deitke_2025_CVPR}.

\noindent\textbf{Implementation Details.}

All methods receive a target image and an object--part query.
For POP and PAGER, we additionally provide a point-annotated support example constructed from a separate PG image with the same query, following POP's support-point selection procedure~\cite{Tsai_2026_CVPR}.
Direct LVLM outputs are evaluated as Point/\texttt{None} predictions, while segmentation masks are converted to points using a distance transform and model-specific no-target decisions are mapped to \texttt{None}.
For POP + Margin Gate and PAGER, rejection thresholds are calibrated on development-set PU negatives under a 10\% false-acceptance budget and fixed for testing.
Further implementation details are provided in the Supplementary Material.

\subsection{Main Results}
\label{sec:main_results}

\subsubsection{Overall Performance on PartCan-Matched}
\label{sec:overall_performance}

Table~\ref{tab:main_results} compares general-purpose LVLMs, grounding models with absent-target handling, and support-based part-pointing methods. GPT-6.1-Sol achieves the highest PPA (69.25\%), but substantially lower $R_1$ (54.00\%), revealing a gap between part localization and ungroundability rejection. In contrast, PAGER achieves high $R_1$ (87.75–89.50\%) across four LVLM backbones, with Molmo-7B-D attaining the highest Avg-PU (62.00\%). These results highlight the distinct challenges of accurate part localization and reliable abstention.

\subsubsection{Object Absence vs. Part Ungroundability }
\label{sec:ou_vs_pu}

Existing grounding models with absent-target handling exhibit substantial OU–PU rejection gaps of 41.00–53.25 percentage points (Table~\ref{tab:main_results}). Even DeRIS, which achieves 98.25\% $R_0$, attains only 57.25\% $R_1$. These findings indicate that object-absence rejection does not guarantee reliable PU rejection, motivating their separate evaluation.

\subsubsection{Effect of Negative Supervision}
\label{sec:negative_supervision}

\begin{table}[t]
\centering
\caption{\textbf{Effect of negative supervision on SAMTok.}
We compare the pretrained model with variants fine-tuned using PG+OU, PG+PU, and PG+OU+PU supervision.
P-FR denotes the proportion of PG examples predicted as None.
Results are reported on PartCan-Matched (\%).}
\label{tab:negative_supervision}

\small
\setlength{\tabcolsep}{4pt}
\renewcommand{\arraystretch}{1.15}

\begin{tabular*}{\columnwidth}{@{\extracolsep{\fill}}l!{\vrule width 0.2pt}ccccc@{}}
\toprule
\textbf{Supervision} &
\textbf{PPA} &
\textbf{P-FR} &
\textbf{$R_0$} &
\textbf{$R_1$} &
\textbf{Avg-PU} \\
\midrule
Pretrained & 42.25 & 6.50 & 80.50 & 27.25 & 34.75 \\
PG+OU & 46.25 & 3.25 & 94.75 & 15.25 & 30.75 \\
PG+PU & 36.50 & 33.75 & 98.00 & 81.50 & 59.00 \\
PG+OU+PU & 39.75 & 23.50 & 96.75 & 69.25 & 54.50 \\
\bottomrule
\end{tabular*}
\end{table}

\begin{table}[t]
\centering
\caption{\textbf{Ablation study of Groundability-Aware Abstention Gate in PAGER on PartCan-Matched.}
Avg-PU (\%) is reported for margin-only, DINO-only, and combined gating across four LVLM backbones, with point localization fixed within each backbone. All variants use an identical point localization pipeline, differing only in their rejection scores.}
\label{tab:ablation}

\small
\setlength{\tabcolsep}{2pt}
\renewcommand{\arraystretch}{1.15}

\begin{tabular*}{\columnwidth}{@{\extracolsep{\fill}}l!{\vrule width 0.2pt}ccc@{}}
\toprule
\textbf{Backbone} &
\textbf{Margin-only} &
\textbf{DINO-only} &
\textbf{Combined} \\
\midrule
Qwen2.5-VL-7B~\cite{Bai_2025_Qwen25VL}
& 58.13 & 55.75 & \textbf{59.13} \\
Qwen3-VL-8B~\cite{Bai_2025_Qwen3VL}
& 61.38 & 55.88 & \textbf{61.88} \\
Ovis2.5-9B~\cite{Lu_2025_Ovis25}
& 60.13 & 55.13 & \textbf{60.38} \\
Molmo-7B-D~\cite{Deitke_2025_CVPR}
& \textbf{62.00} & 57.13 & \textbf{62.00} \\
\bottomrule
\end{tabular*}
\end{table}

Table~\ref{tab:negative_supervision} shows that OU supervision improves object-absence rejection but fails to improve PU rejection. In contrast, PU supervision substantially increases $R_1$ from 15.25\% to 81.50\% compared with OU supervision, while also increasing false rejection of groundable parts. Mixing both negative types reduces positive false rejection but lowers PU rejection accuracy. These results highlight the importance of PU-specific supervision and the trade-off between part-level rejection and positive localization.

\subsection{Benchmark Diagnostic Analysis}
\label{sec:benchmark_diagnostic}

\begin{figure*}[t]
    \centering

    \includegraphics[width=\textwidth]{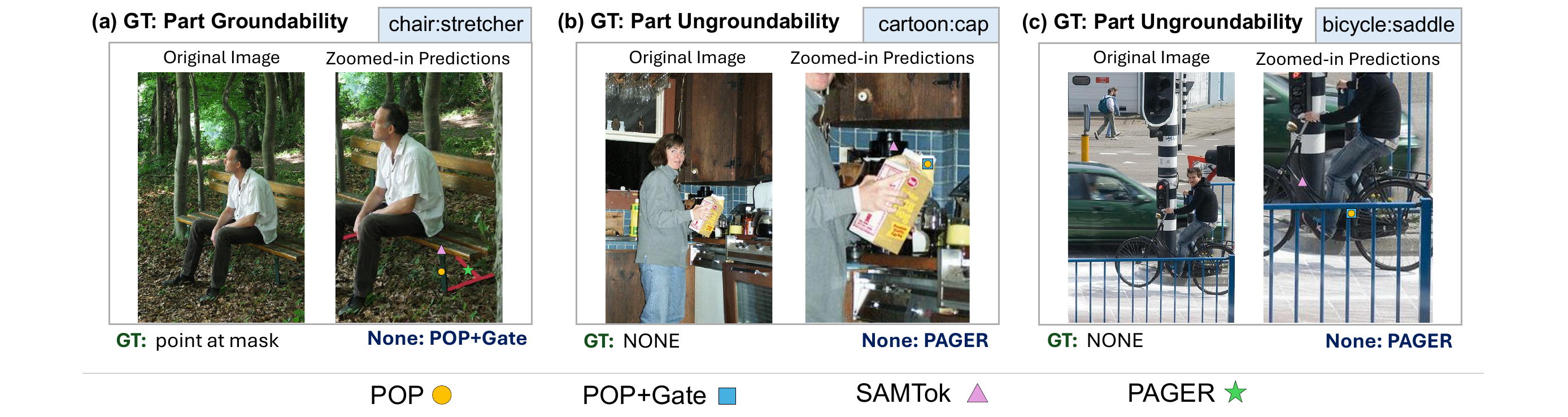}
    \caption{\textbf{Qualitative comparison of part pointing and abstention across methods.}
    For each example, the left panel shows the original image, and the right panel overlays predictions from POP, POP+Gate, SAMTok, and our PAGER, with zoomed-in views.
    Colored markers denote predicted points, while methods returning \texttt{None} are listed below.
    PAGER correctly localizes the queried part in the Part Groundability (PG) case (a) and abstains in the Part Ungroundability (PU) cases (b) due to structural absence and (c) due to visual ungroundability despite the plausible existence of the part.}
    \label{fig:qualitative_comparison}

    \vspace{4mm}

    \includegraphics[width=\textwidth]{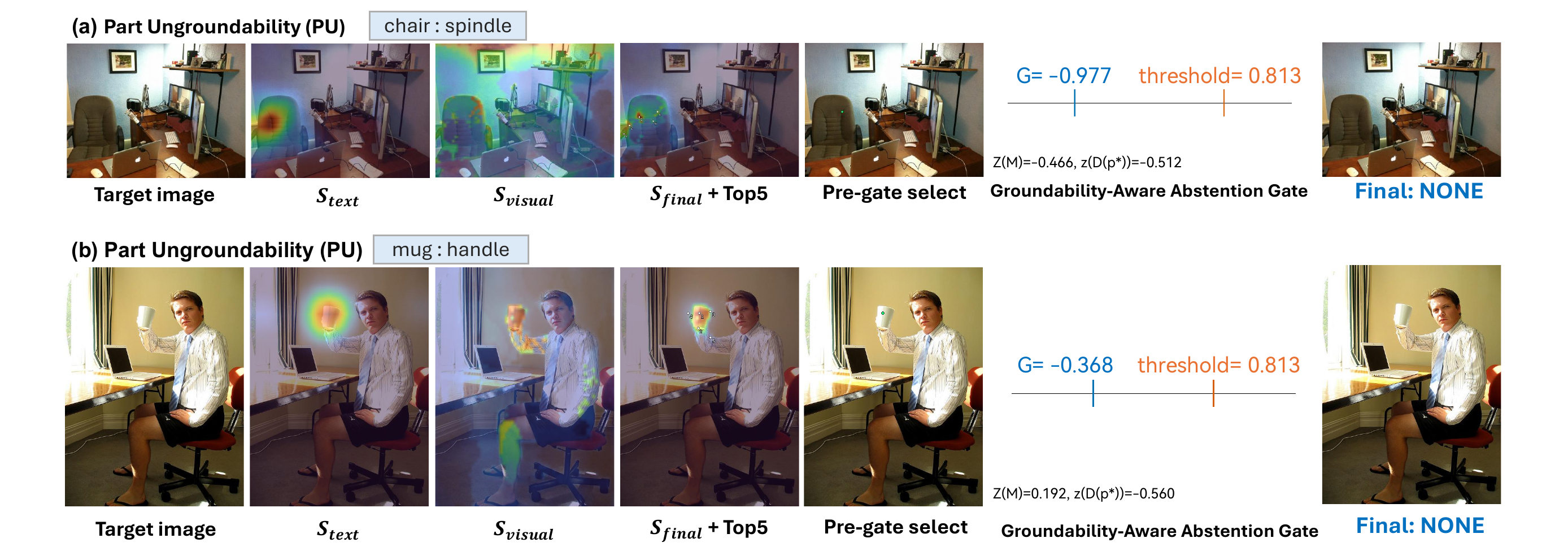}
    \caption{\textbf{Visualization of PAGER's process.}
    For (a) chair--spindle and (b) mug--handle, we show the LVLM attention ($S_{\mathrm{text}}$), DINOv3 correspondence ($S_{\mathrm{visual}}$), fused localization map ($S_{\mathrm{final}}$) with the top-5 candidates, and the selected point before abstention gating. The chair–spindle example shows diffuse visual correspondence, whereas mug–handle produces a concentrated fused response despite the queried handle being invisible.
    Although a candidate point is selected in both cases, the gate score falls below the calibrated threshold, leading to abstention.}
    \label{fig:internal_evidence}
\end{figure*}

PU rejection varies across ungroundability reasons. For example, GPT-6.1-Sol achieves 77.9\% $R_1$ on out-of-frame cases but only 48.2\% on viewpoint-related cases. This variation highlights the diagnostic value of PartCan beyond aggregate accuracy. Detailed analyses across ungroundability reasons, object sizes, and Dev-seen/unseen queries are provided in the Supplementary Material.

\subsection{Ablation Study}
\label{sec:ablation_study}
\noindent\textbf{Rejection Signals.}
To evaluate the contribution of different rejection signals, we compare three gating strategies across four LVLM backbones on PartCan-Matched (Table~\ref{tab:ablation}). Combined gating outperforms margin-only gating on three of the four backbones and matches its performance on Molmo-7B-D, while consistently outperforming DINO-only gating. This consistent performance supports the use of combined visual and margin evidence for groundability-aware abstention. 

\enlargethispage{-\baselineskip}
\noindent\textbf{Prompt Formulation.}
We compare our groundability-oriented Yes/No prompt with POP's pointing prompt on Qwen2.5-VL-7B, keeping the downstream pipeline fixed and calibrating each prompt separately. Despite similar ungated PPA (49.00\% vs. 49.50\%), the Yes/No prompt improves Avg-PU from 56.63\% to 59.13\% (+2.50 pp; 95\% paired cluster-bootstrap CI: [0.26, 4.63] pp). Full results and bootstrap details are provided in the Supplementary Material.

\subsection{Qualitative Results}
\label{sec:qualitative_results}

\enlargethispage{-\baselineskip}
The qualitative examples highlight the distinction between part localization and abstention (Fig.~\ref{fig:qualitative_comparison}).
While PAGER correctly handles both groundable and ungroundable cases, the compared methods exhibit localization errors or unsupported point predictions.
The internal evidence visualizations (Fig.~\ref{fig:internal_evidence}) further show that candidate localization can produce plausible responses even when the queried part is not visually groundable, motivating a separate groundability-aware \mbox{abstention decision.}

\section{Conclusion}
\label{sec:conclusion}
We introduced \textbf{PartCan}, a benchmark for part-level grounding with abstention, and \textbf{PAGER}, a training-free point-or-abstain method. PartCan distinguishes object absence from part-level visual ungroundability, revealing substantial gaps between object-absence and part-ungroundability rejection. PAGER combines attention-based point localization with groundability-aware abstention, improving both positive pointing accuracy and PU rejection accuracy over POP + Margin Gate. Together, these results highlight the need to evaluate not only where to point, but also when to abstain.

\section*{LLM Usage Statement}

We used ChatGPT and OpenAI Codex to assist with various stages
of this research, including brainstorming and methodological
discussions, literature review and reference organization,
experimental design, code development and debugging, statistical
analysis, and manuscript writing and language refinement.
The authors critically reviewed and verified the AI-assisted
outputs, including the implementation, experimental analyses,
references, and manuscript content. All research decisions,
experimental findings, and conclusions remain the responsibility
of the authors.

{
    \small
    \bibliographystyle{ieeenat_fullname}
    \bibliography{main}
}

\flushcolsend
\clearpage
\raggedcolsend
\clearpage
\appendix
\maketitlesupplementary

\preprintbottom
\renewcommand{\topfraction}{0.90}
\renewcommand{\bottomfraction}{0.85}
\renewcommand{\textfraction}{0.08}
\renewcommand{\floatpagefraction}{0.75}
\renewcommand{\dbltopfraction}{0.92}
\renewcommand{\dblfloatpagefraction}{0.75}
\setcounter{topnumber}{4}
\setcounter{bottomnumber}{3}
\setcounter{totalnumber}{6}
\setcounter{dbltopnumber}{3}
\setlength{\textfloatsep}{10pt plus 2pt minus 3pt}
\setlength{\floatsep}{8pt plus 2pt minus 2pt}
\setlength{\intextsep}{8pt plus 2pt minus 2pt}
\setlength{\dbltextfloatsep}{10pt plus 2pt minus 3pt}
\setlength{\dblfloatsep}{8pt plus 2pt minus 2pt}

\section{PartCan Benchmark Construction and Validation}
\label{sec:supp_partcan_benchmark_construction_and_validation}

We provide additional details on PartCan construction, human annotation, and dataset statistics. PartCan is constructed through automatic candidate generation, human verification of part groundability,  pairing of verified examples, and dataset splitting. Importantly, missing part annotations are used only for candidate generation, not as ground-truth evidence of visual ungroundability.

\subsection{Dataset Construction and Filtering}

\noindent \textbf{Candidate generation.} We construct PartCan from PACO-LVIS using object--part annotations, taxonomy relationships, instance annotations, and segmentation masks. For Part Groundability (PG) and Part Ungroundability (PU) candidates, we require exactly one annotated instance of the queried object category in the PACO-LVIS annotations and a target-object bounding box with a shorter side of at least 32 pixels.
For each target object instance, we consider
part categories defined for its object category
in the PACO-LVIS taxonomy.
PU candidates are generated from part categories
that lack an annotation for the target instance,
provided that at least two other part categories
are annotated.
These conditions identify candidates for human
verification rather than establishing PU ground truth. PG candidates require a valid queried-part segmentation mask containing at least 196 foreground pixels, followed by annotation quality assurance.

\noindent \textbf{Verified pair construction.} Human verification yielded 1,849 unique PU negatives, of which 1,434 were incorporated into the final PG--PU pairs. The remaining 415 verified negatives were not included because valid pairs satisfying the matching constraints could not be constructed.
Each pair shares an object--part query and a point-annotated support example, while the PG target, PU target, and support image are distinct. Matching uses validated components without relying on model predictions or test performance.
All 1,434 final pairs have human quality-assurance evidence for their constituent PG, PU, and support examples. All 518 unique support points were verified to lie within their corresponding part masks. Among the final pairs, 1,156 have prior whole-pair quality-assurance records, while 278 were assembled from individually verified components.

\noindent\textbf{Dataset splitting and matched evaluation.}
The PU track contains 1,034 development pairs and
400 test pairs, covering 44 object categories and
209 object--part categories.
Development and test images are disjoint across
target and support roles.
The test set contains at most 30 pairs per object
category and six pairs per object--part category.

PartCan-Matched extends the fixed 400 PG--PU
test pairs with 400 OU targets, producing
400 PG--OU--PU triplets.
Each triplet shares the same object--part query
and point-annotated support example.
OU targets are selected using explicit
object-absence metadata from PACO-LVIS,
while reducing differences in image resolution
and aspect ratio relative to the corresponding
PU targets.
Other image-level factors, including scene
content and background, are not explicitly
controlled.
Model predictions and performance scores
are not used during matching.

The complementary OU Full track contains
18,154 PG--OU pairs derived from the POP
evaluation set and PACO-LVIS object-absence
metadata.
Unlike PU negatives, OU negatives are not
subjected to the same human-verification protocol.

\subsection{Human Annotation Protocol and Agreement}
\label{sec:supp_human_annotation}

\noindent\textbf{Groundability annotation.}
Two annotators assessed PU candidates using three labels:

\begin{itemize}
    \item \texttt{GROUNDABLE}: The queried part is
    visually identifiable and can be reliably pointed
    to, including partially visible parts.

    \item \texttt{NOT\_GROUNDABLE}: The parent object
    is present, but the queried part cannot be reliably
    localized from the available visual evidence.

    \item \texttt{AMBIGUOUS}: Groundability cannot
    be confidently determined because of uncertain
    visibility, image quality, or part definitions.
\end{itemize}

\begin{figure*}[!tp]
    \centering
    \includegraphics[width=0.78\textwidth]
    {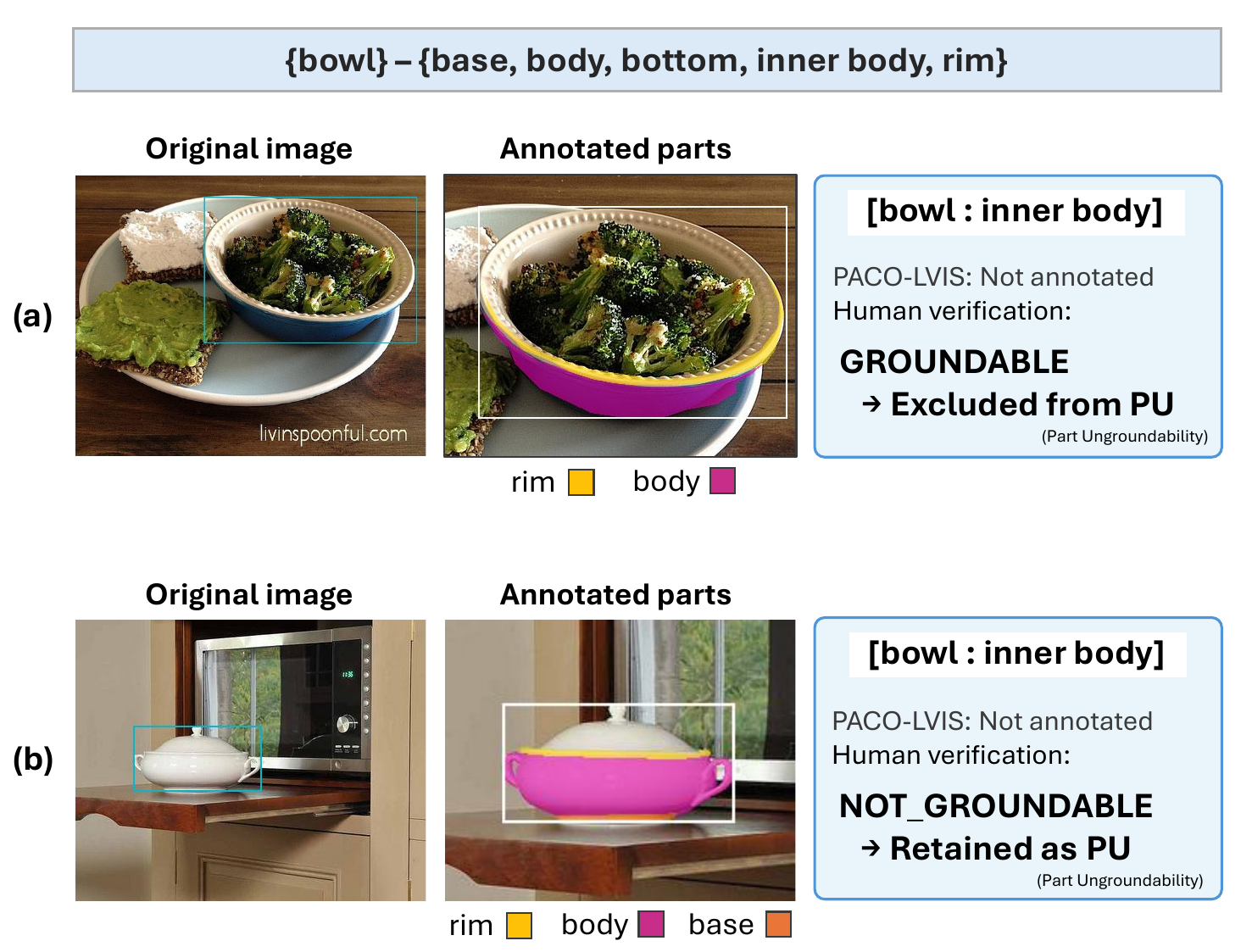}
    \caption{
    \textbf{Human verification of missing part annotations.}
    The top bar lists all part categories defined for
    \textit{bowl} in the PACO-LVIS taxonomy.
    The left column shows the original images with
target-object bounding boxes, while the middle
column shows the available PACO-LVIS part masks.
    Both examples lack an annotation for the queried
    part (\textit{inner body}).
    (a) Although only the rim and body are annotated,
    the inner body is visually identifiable.
    The candidate is labeled \texttt{GROUNDABLE}
    and excluded from the PU set.
    (b) The rim, body, and base are annotated,
    but the inner body is occluded by the lid.
    The candidate is labeled \texttt{NOT\_GROUNDABLE}
    and retained as PU.
    These examples demonstrate that annotation absence
    alone is insufficient to establish visual
    ungroundability.
    }
    \label{fig:supp_human_verification}
\end{figure*}

Groundability is judged from visual evidence rather
than assumptions about a part's physical existence.
Annotators were provided with the object--part query
and a bounding box identifying the target instance.
This annotation-only bounding box was not provided
to evaluated models. Disagreements and uncertain
cases were subjected to additional review, and
ambiguous cases were excluded from the final benchmark.
Figure~\ref{fig:supp_human_verification} illustrates
why human verification is necessary: the absence
of a part annotation in PACO-LVIS does not necessarily
imply that the queried part is visually ungroundable.

\begin{table}[!htbp]
    \centering
    \small
    \setlength{\tabcolsep}{4pt}
    \renewcommand{\arraystretch}{1.10}
    \caption{
    \textbf{Human Groundability Annotation Agreement.}
    Confusion matrix for 2,416 PU candidates with
    paired submitted labels from Waves 2--6,
    before disagreement review.
    Rows and columns correspond to Annotators A
    and B, respectively.
    Pilot and Wave 1 are excluded from this
    agreement cohort but contribute to the
    final PU set.
    }
    \label{tab:supp_s1}
    \begin{tabular}{@{}lrrr@{}}
        \toprule
        \textbf{Annotator A / B}
        & \textbf{Groundable}
        & \shortstack{\textbf{Not}\\\textbf{Groundable}}
        & \textbf{Ambiguous} \\
        \midrule
        Groundable     & 635 & 279   & 11 \\
        Not Groundable & 83  & 1,268 & 11 \\
        Ambiguous      & 30  & 79    & 20 \\
        \bottomrule
    \end{tabular}
\end{table}

\noindent\textbf{Inter-annotator agreement.}
The candidate-level agreement reported in the main
paper is computed on the 2,416 PU candidates with
paired submitted labels from Waves 2--6, before
disagreement review.
As shown in Table~\ref{tab:supp_s1}, the two
annotators agreed on 1,923 cases, yielding
79.59\% raw agreement and an unweighted
Cohen's $\kappa$ of 0.593.
The corresponding 95\% confidence intervals
are [77.96\%, 81.17\%] and [0.562, 0.622],
estimated using 2,000 target-image
cluster-bootstrap resamples.
Agreement is lower for \texttt{AMBIGUOUS}
judgments, reflecting the difficulty of
borderline cases.

\noindent\textbf{Annotation cohorts and retained negatives.}
The earlier Pilot and Wave 1 cohorts are excluded
from Table~\ref{tab:supp_s1} because their paired
annotation records correspond to different review
stages: revised A and earlier B judgments for Pilot,
and initial A and later full B judgments for Wave 1.
The final 1,434 PU negatives comprise 214 Pilot,
272 Wave 1, and 948 Waves 2--6 cases, and thus
are not a subset of the Table~\ref{tab:supp_s1}
cohort alone.

Among the retained negatives, 1,284 (89.54\%)
have matching \texttt{NOT\_GROUNDABLE} labels
in their linked annotation records, including
189 Pilot, 233 Wave 1, and 862 Waves 2--6 cases.
The remaining 150 cases had differing submitted
labels and were retained following additional review.
This conditional label concordance characterizes
the selected negatives across multiple review
cohorts rather than overall inter-annotator
reliability.

\noindent\textbf{Quality assurance.}
Groundability labels, ungroundability-reason
annotations, and localization annotations were
verified separately.
Positive masks and target instances were checked
for annotation validity, while support points
were verified against their corresponding
part masks.

\subsection{Dataset Statistics and Ungroundability Reasons}
\label{sec:supp_dataset_statistics}

\noindent \textbf{Category coverage.} The PU track covers 44 object categories and 209 object--part categories. Of the 400 test pairs, 333 correspond to object--part categories appearing in development, while 67 belong to 54 development-unseen categories.

\begin{table}[!htbp]
\centering
\small
\setlength{\tabcolsep}{5pt}
\renewcommand{\arraystretch}{1.10}
\caption{\textbf{Distribution of Part-Ungroundability Reasons.} Counts of PU examples across the development
and test splits.}
\label{tab:supp_s2}
\begin{tabular}{@{}lrrr@{}}
\toprule
\textbf{Reason} & \textbf{Dev} & \textbf{Test} & \textbf{Total} \\
\midrule
Occlusion & 177 & 83 & 260 \\
Out-of-frame / cropping & 160 & 77 & 237 \\
Viewpoint limitation & 188 & 56 & 244 \\
Interpreted structural absence & 49 & 32 & 81 \\
Legacy structural / non-visible & 458 & 152 & 610 \\
Uncertain cause & 2 & 0 & 2 \\
\textbf{Total} & \textbf{1,034} & \textbf{400} & \textbf{1,434} \\
\bottomrule
\end{tabular}
\end{table}

\noindent \textbf{Ungroundability reasons.} Table~\ref{tab:supp_s2} summarizes the reason
annotations for all 1,434 PU negatives.
Each example is assigned one coarse label describing
the apparent cause of visual ungroundability.
These labels are used only for diagnostic analysis.
Reason metadata combines 224 newly reviewed cases with 1,210 previously recorded annotations with traceable provenance. The legacy structural/non-visible category encompasses broader non-visibility descriptions and should not be interpreted as confirmed physical absence. Uncertain cause refers to uncertainty about the reason for ungroundability, not the final groundability label.

\noindent \textbf{Object-size balancing.} Relative object size is defined as the target-object bounding-box area divided by the full image area. The test set is balanced separately for PG
and PU across three relative object-size bins.
Each condition contains 133 small, 133 medium,
and 134 large examples.
The bin thresholds are fixed at 0.027
and 0.112. These bins differ from COCO's absolute object-area definitions.

\section{Implementation Details}
\label{sec:supp_implementation_details}

\subsection{Model and Inference Configurations}

PAGER uses four frozen LVLM backbones:
Qwen2.5-VL-7B-Instruct, Qwen3-VL-8B-Instruct,
Ovis2.5-9B, and Molmo-7B-D, together with
DINOv3 ViT-L/16 for visual correspondence.
All models remain frozen during inference.
Each LVLM receives only the target image and
object--part query, while the point-annotated
support example is used exclusively for
DINO-based correspondence.
For DINOv3, target and support images are
resized to $1024\times1024$ using bilinear
interpolation without preserving their original
aspect ratios. No cropping or padding is applied.
We extract the final-layer patch features,
excluding the CLS and register tokens, to obtain
a $64\times64$ feature grid. The annotated support
point is mapped to the corresponding single patch
using its normalized image coordinates.
L2-normalized patch features are compared using
cosine similarity.
Each LVLM uses its native image preprocessing.
Molmo retains the dual-stream attention processing
of the evaluated POP implementation.

\subsection{Attention Head Selection and Prompting}
\label{sec:supp_attention_heads_prompting}

\noindent\textbf{Visual retrieval head selection.}
PAGER uses three visual retrieval heads (VRHs)
per backbone. For Qwen2.5-VL and Qwen3-VL,
we adopt the top three heads from the
backbone-specific RefCOCO rankings reported
by Park et al.~\cite{Park_2026_VRH}.
For Ovis and Molmo, we independently rank
language-model attention heads using 200
expression--image examples (81 unique images)
from the RefCOCO validation split.
The Ovis and Molmo head-selection examples
were checked against PartCan development
and test target and support images using
COCO image identifiers and RGB hashes,
and overlapping images were excluded.

For each example, the model generates a
bounding-box response. Using teacher forcing
on the generated response, we extract attention
from the output-token positions, including EOS.
For each head, we sum the attention weights
over visual tokens overlapping the ground-truth
referent box, average over output tokens,
and then average across examples.
The ground-truth box is used only for head
scoring and is not included in the model input.
The three highest-scoring heads are selected.

Head selection uses generated-output attention,
whereas PAGER inference uses attention from
the final input subword of the queried part.
PartCan ground-truth annotations are not used
to score or rank the selected heads.
Table~\ref{tab:supp_s3} lists the selected VRHs
for each backbone using zero-based
language-transformer layer and self-attention
head indices.

\begin{table}[!htbp]
\centering
\small
\setlength{\tabcolsep}{7pt}
\renewcommand{\arraystretch}{1.10}
\caption{
\textbf{Selected visual retrieval heads.}
All indices are zero-based
(language-transformer layer, self-attention head)
indices.
}
\label{tab:supp_s3}
\begin{tabular}{@{}lr@{}}
\toprule
\textbf{Backbone} & \textbf{Selected VRHs} \\
\midrule
Qwen2.5-VL-7B & (19,17), (16,0), (18,16) \\
Qwen3-VL-8B & (20,15), (21,10), (18,19) \\
Ovis2.5-9B & (20,15), (21,11), (17,4) \\
Molmo-7B-D & (19,22), (19,17), (19,15) \\
\bottomrule
\end{tabular}
\end{table}

\noindent\textbf{LOC head selection.}
For the LOC comparison in
Sec.~\ref{sec:supp_loc_vrh_comparison},
we use the POP authors' released LOC head
lists for Qwen2.5-VL, Ovis, and Molmo.
For Qwen3-VL, LOC heads are selected on
an external RefCOCO training subset
(1,000 examples) using component-area
entropy ranking.
This single-seed implementation uses the
specified early-layer exclusion and
bottom-row attention filtering; it is not
an exact replication of the original
multi-trial selection protocol.

\noindent\textbf{Attention extraction and aggregation.}
At inference, image-token attention is extracted
from the final input subword of the queried part
using the three selected VRHs.
For Qwen2.5-VL, Qwen3-VL, and Ovis, each head's
attention map is reconstructed on its native
visual-token grid and smoothed using a
$7\times7$ Gaussian kernel ($\sigma=1$).
The smoothed maps are summed across heads and
spatially min--max normalized:

\begin{equation}
S_{\mathrm{text}}=
\operatorname{Norm}\left(
\sum_{h\in\mathcal{H}}
\operatorname{Gaussian}(A_h)
\right).
\end{equation}
The resulting map is resized to the
$64\times64$ correspondence grid.
For Molmo, the low-resolution attention map
is first interpolated to the high-resolution
grid. The six resulting stream/head maps are
individually smoothed and min--max normalized
before summation. The aggregated map is then
normalized again and resized to $64\times64$.

\noindent\textbf{Prompt and readout positions.}
We use the following groundability-oriented
user prompt:
\begin{quote}
\small
Answer yes or no. In this image, can you see
the \{object\}'s \{part\}
\end{quote}
The prompt is embedded in each backbone's
native chat template.
Qwen2.5-VL additionally uses the system message
\texttt{You are a helpful assistant},
while Molmo uses the \texttt{User:}/
\texttt{Assistant:} template of the evaluated
POP implementation.
The attention map is read from the final
input subword of the queried part.
In contrast, the Yes/No margin is computed
from the next-token logits after the complete
backbone-native assistant-generation prefix,
immediately before the first assistant
content token.

\noindent\textbf{Yes/No logit margin.}
For each backbone, we independently tokenize
the variants \texttt{"yes"}, \texttt{"Yes"},
\texttt{"\textvisiblespace yes"}, and
\texttt{"\textvisiblespace Yes"}, together
with the corresponding No variants, without
adding special tokens.
Only single-token variants are retained,
and duplicate token IDs are removed.
Let $V_{\mathrm{yes}}$ and $V_{\mathrm{no}}$
denote the resulting token-ID sets.
For an input sequence of length $T$,
the margin is computed from FP32 logits as
\begin{equation}
M=
\operatorname{LSE}
\left(L_{T-1,V_{\mathrm{yes}}}\right)
-
\operatorname{LSE}
\left(L_{T-1,V_{\mathrm{no}}}\right).
\end{equation}
The margin is obtained without generating
an explicit Yes/No response.

\subsection{Candidate Selection and Abstention Calibration}

\noindent\textbf{Candidate generation.}
The element-wise product of $S_{\mathrm{text}}$
and $S_{\mathrm{visual}}$ on the $64\times64$
grid is resized to $128\times128$ using
bilinear interpolation.
We extract the top five candidates using
greedy distance-based suppression with
a minimum separation of eight grid cells.

\noindent\textbf{Candidate scoring and re-ranking.}
For a candidate $p=(y,x)$ on the $128\times128$
grid, the corresponding $64\times64$ cell is
\begin{equation}
    \bar{p} =
    \left(
    \left\lfloor y/2 \right\rfloor,
    \left\lfloor x/2 \right\rfloor
    \right).
\end{equation}
We compute $D(p)=(F(\bar{p})+B(\bar{p}))/2$
from the original correspondence scores,
without spatial min--max normalization.
The local attention score $T(p)$ is the mean
of $S_{\mathrm{text}}$ within a $3\times3$
neighborhood centered at $\bar{p}$, excluding
out-of-grid cells.
Both scores are evaluated without interpolation.
Candidates are re-ranked using
$D(p)+0.15T(p)$, and the selected cell center
is mapped back to the original image coordinates.

\noindent\textbf{Groundability calibration.}
For each backbone, the normalization statistics
are estimated from all 1,034 PG and 1,034 PU
development episodes.
Under the 10\% PU false-acceptance budget,
at most 103 development PU examples may
receive a point prediction.
The threshold is placed immediately above
the 104th highest PU score, rejecting tied
scores at the boundary.
The normalization statistics and threshold
remain fixed during testing.

\subsection{Baseline Implementation and Evaluation}
\label{sec:supp_baseline_implementation}

\noindent\textbf{Common evaluation protocol.}
All methods are evaluated on PartCan-Matched,
comprising 400 triplets (1,200 episodes).
Each triplet shares an object--part query and
a point-annotated support example.
Support examples are provided only to POP-based
methods and PAGER; other baselines receive
the target image and query.
PG predictions are correct when the predicted
point lies within the ground-truth part mask,
whereas OU and PU predictions require a valid
\texttt{None}. Invalid predictions are counted
as incorrect rather than successful rejection.

\noindent\textbf{Direct LVLMs.}
Direct LVLMs are prompted to output a point
on the visually identifiable queried part
or abstain when it cannot be grounded.
Predictions are parsed into a common JSON
format with \texttt{status}, \texttt{x},
and \texttt{y}. Malformed or inconsistent
outputs are counted as invalid.
Qwen2.5-VL predicts original-image pixel
coordinates, while Qwen3-VL uses normalized
0--1000 coordinates converted to the original
image dimensions. GPT-based models use
provider-structured JSON output with coordinates
mapped back to the original image resolution.
The Qwen results in the main comparison
use typed Point/None JSON output.

\noindent\textbf{Segmentation baselines.}
ReLA and CoHD use their native no-target
classifiers, whereas DeRIS applies its
official score threshold of 0.9.
All three models receive the canonical
object--part expression without additional
Yes/No prompting.
Predictions indicating target presence but
yielding empty masks are counted as invalid.

\noindent\textbf{SAMTok.}
SAMTok uses its native mask-token decoder
without an additional calibrated gate.
Explicit no-target outputs and valid empty
masks are mapped to \texttt{None};
malformed mask-token outputs are invalid.
Further details are provided in
Sec.~\ref{sec:supp_negative_supervision_study}.

\noindent\textbf{Mask-to-point conversion.}
For valid non-empty masks, we select the
largest 8-connected component and return
the point maximizing its L2 distance
transform. Valid bounding boxes are
converted to their center points.

\noindent\textbf{Official POP and POP + Margin Gate.}
We run the official POP implementation on
PartCan-Matched using its original imperative
prompt, three LOC heads, and argmax point
selection with the fixed support example.
POP + Margin Gate retains the official POP
point and computes a Yes/No logit margin
from the same Qwen2.5-VL-7B forward pass.
A scalar threshold is calibrated on the
1,034 development PU examples under a
10\% false-acceptance budget and kept fixed
during testing.
Unlike PAGER, this baseline retains POP's
imperative prompt, LOC heads, and original
point predictions. It is therefore distinct
from PAGER's margin-only ablation, which
uses the PAGER localization pipeline and
Yes/No prompt.

\section{Additional Experimental Results and Analysis}
\label{sec:supp_additional_experimental_results_and_analysis}

\subsection{Performance Across Ungroundability Reasons}
\label{sec:supp_reason_performance}

\begin{table*}[!tp]
\centering
\caption{\textbf{Part-Ungroundability Rejection by Reason.} Reason-wise PU rejection accuracy ($R_1$, \%) on PartCan-Matched. All models are evaluated on the same 400 PU test examples. $N$ denotes the number of examples per reason. SAMTok uses the pretrained T0 configuration with the \texttt{No target.} prompt, and direct Qwen3-VL uses typed-JSON output. Invalid predictions are counted as incorrect. Occ.: occlusion; Out-of-frame: out-of-frame or cropping; Structural: interpreted structural absence; Legacy: legacy structural/non-visible.}
\label{tab:supp_reason_unified_test}

\small
\setlength{\tabcolsep}{10pt}
\renewcommand{\arraystretch}{1.10}

\begin{tabular}{@{}lrrrrr@{}}
\toprule
\textbf{Model}
& \textbf{Occ.}
& \textbf{Out-of-frame}
& \textbf{Viewpoint}
& \textbf{Structural}
& \textbf{Legacy} \\
\midrule
\textbf{$N$}
& \textbf{83}
& \textbf{77}
& \textbf{56}
& \textbf{32}
& \textbf{152} \\
\midrule
Direct Qwen3
& 62.65 & 68.83 & 71.43 & 65.63 & 68.42 \\
GPT-6.1-Sol
& 55.42 & 77.92 & 48.21 & 40.63 & 46.05 \\
SAMTok (T0)
& 14.46 & 29.87 & 14.29 & 28.13 & 37.50 \\
ReLA
& 45.78 & 48.05 & 41.07 & 31.25 & 28.95 \\
POP + Margin Gate
& 86.75 & 92.21 & 87.50 & 81.25 & 87.50 \\
\midrule
PAGER--Qwen2.5
& 90.36 & 90.91 & 89.29 & 93.75 & 86.84 \\
PAGER--Qwen3
& 89.16 & 89.61 & 91.07 & 87.50 & 89.47 \\
PAGER--Ovis
& 83.13 & 87.01 & 87.50 & 90.63 & 90.13 \\
PAGER--Molmo
& 85.54 & 96.10 & 87.50 & 84.38 & 90.13 \\
\bottomrule
\end{tabular}
\end{table*}

We analyze part-ungroundability rejection accuracy
($R_1$) across the PU reason categories described
in Sec.~\ref{sec:supp_partcan_benchmark_construction_and_validation}.
For each category, $R_1$ measures the percentage
of PU examples for which a model correctly outputs
\texttt{None}. We evaluate nine model configurations
on the same 400 held-out PU test examples, including
direct LVLMs, rejection-aware grounding models,
POP + Margin Gate, and four PAGER backbones.

\noindent\textbf{Reason-wise performance differences.}
Table~\ref{tab:supp_reason_unified_test} reveals
substantial variation in PU rejection across
ungroundability reasons. For example, GPT-6.1-Sol
achieves 77.92\% $R_1$ on out-of-frame cases,
but only 48.21\% on viewpoint-related cases
and 40.63\% on interpreted structural-absence
cases. SAMTok also exhibits low rejection
accuracy on occlusion (14.46\%) and viewpoint
(14.29\%) cases.

\noindent\textbf{PAGER across backbones.}
The four PAGER variants achieve relatively high
rejection accuracy across the evaluated reasons,
although their performance patterns differ.
PAGER--Qwen2.5 achieves 93.75\% on interpreted
structural absence (30/32), while PAGER--Molmo
achieves 96.10\% on out-of-frame cases (74/77).
However, PAGER does not outperform POP + Margin
Gate on every reason. For example, PAGER--Qwen2.5
achieves lower rejection accuracy on out-of-frame
and legacy non-visible cases. Moreover, no single
reason is consistently the most challenging
across all four PAGER backbones.

\noindent\textbf{Interpretation and limitations.}
Reason categories differ in sample size and
object--part composition. In particular, the
interpreted structural-absence category contains
only 32 test examples. The legacy structural/
non-visible category is a coarse annotation label encompassing multiple forms of non-visibility and should not be interpreted
as confirmed physical absence of the queried part.
Reason labels are used only for diagnostic
evaluation and are not provided as model inputs.
The PAGER variants use their original
development-calibrated thresholds without
test-time recalibration.
Accordingly, small differences across reasons
or backbones should not be interpreted as
statistically established rankings or isolated
causal effects. Finally, $R_1$ alone does not
capture overall point-or-abstain performance;
positive pointing accuracy and false rejection
must also be considered.

\subsection{Object Size and Development-Seen/Unseen Analysis}
\label{sec:supp_size_seen_unseen}

\begin{table*}[!tp]
\centering
\small
\setlength{\tabcolsep}{5pt}
\renewcommand{\arraystretch}{1.10}
\caption{
\textbf{Performance across object-size bins.}
Results on PartCan-Matched (\%).
P-FR denotes the percentage of PG examples
for which the final prediction is \texttt{None}.
Size bins are defined by relative parent-object
bounding-box area.
The small, medium, and large bins contain
133, 133, and 134 examples per PG or PU
condition, respectively.
}
\label{tab:supp_s4}
\begin{tabular}{@{}lrrrrrrrrr@{}}
\toprule
& \multicolumn{3}{c}{\textbf{Small}}
& \multicolumn{3}{c}{\textbf{Medium}}
& \multicolumn{3}{c}{\textbf{Large}} \\
\cmidrule(lr){2-4}
\cmidrule(lr){5-7}
\cmidrule(lr){8-10}
\textbf{Model}
& \textbf{PPA} & \textbf{$R_1$} & \textbf{P-FR}
& \textbf{PPA} & \textbf{$R_1$} & \textbf{P-FR}
& \textbf{PPA} & \textbf{$R_1$} & \textbf{P-FR} \\
\midrule
Direct Qwen3
& 25.56 & 70.68 & 38.35
& 36.09 & 65.41 & 20.30
& 47.01 & 66.42 & 14.93 \\
GPT-6.1-Sol
& 68.42 & 42.11 & 5.26
& 66.17 & 54.89 & 3.76
& 73.13 & 64.93 & 3.73 \\
SAMTok (T0)
& 34.59 & 24.06 & 8.27
& 42.11 & 25.56 & 6.02
& 50.00 & 32.09 & 5.22 \\
ReLA
& 2.26 & 59.40 & 51.13
& 6.77 & 41.35 & 29.32
& 8.96 & 13.43 & 14.18 \\
POP + Margin Gate
& 8.27 & 88.72 & 76.69
& 25.56 & 87.97 & 56.39
& 22.39 & 86.57 & 64.18 \\
PAGER (Qwen2.5-VL)
& 15.04 & 90.23 & 66.92
& 30.83 & 86.47 & 50.38
& 41.04 & 91.04 & 44.03 \\
\bottomrule
\end{tabular}
\end{table*}

\begin{table*}[!tp]
\centering
\caption{\textbf{Performance on Development-Seen and Unseen Queries.}
Results on PartCan-Matched (\%).
$\Delta$ denotes unseen minus seen in percentage points.
Brackets indicate 95\% shared target-image cluster-bootstrap
confidence intervals (2,000 draws).
All six configurations use the same 333 seen and 67 unseen
examples per label.}
\label{tab:supp_seen_unseen}

\small
\setlength{\tabcolsep}{5pt}
\renewcommand{\arraystretch}{1.10}

\begin{tabular}{@{}lrrrlrrrl@{}}
\toprule
& \multicolumn{4}{c}{\textbf{PPA (\%)}}
& \multicolumn{4}{c}{\textbf{$R_1$ (\%)}} \\
\cmidrule(lr){2-5}
\cmidrule(l){6-9}
\textbf{Model}
& \textbf{Seen}
& \textbf{Unseen}
& \textbf{$\Delta$}
& \textbf{95\% CI}
& \textbf{Seen}
& \textbf{Unseen}
& \textbf{$\Delta$}
& \textbf{95\% CI} \\
\midrule
Direct Qwen3 (typed JSON)
& 37.54 & 29.85 & $-7.69$ & $[-19.73, 4.73]$
& 67.57 & 67.16 & $-0.40$ & $[-14.24, 12.46]$ \\
GPT-6.1-Sol
& 68.17 & 74.63 & $+6.46$ & $[-7.02, 18.39]$
& 54.05 & 53.73 & $-0.32$ & $[-14.88, 13.09]$ \\
SAMTok (T0)
& 43.24 & 37.31 & $-5.93$ & $[-19.39, 7.88]$
& 28.23 & 22.39 & $-5.84$ & $[-17.24, 6.65]$ \\
ReLA
& 6.61 & 2.99 & $-3.62$ & $[-8.01, 1.86]$
& 37.24 & 41.79 & $+4.55$ & $[-10.33, 19.19]$ \\
POP + Margin Gate
& 19.52 & 14.93 & $-4.59$ & $[-13.24, 4.53]$
& 87.39 & 89.55 & $+2.16$ & $[-6.71, 10.46]$ \\
PAGER (Qwen2.5-VL)
& 29.13 & 28.36 & $-0.77$ & $[-11.11, 11.01]$
& 88.89 & 91.04 & $+2.16$ & $[-6.57, 9.53]$ \\
\bottomrule
\end{tabular}
\end{table*}

\noindent\textbf{Object-size analysis.}
Table~\ref{tab:supp_s4} reports PPA, $R_1$,
and P-FR across the parent-object size bins
defined in Sec.~\ref{sec:supp_dataset_statistics}.
Most methods achieve lower PPA on smaller objects.
For PAGER with Qwen2.5-VL, PPA increases from
15.04\% to 41.04\% from small to large objects,
while P-FR decreases from 66.92\% to 44.03\%.
Meanwhile, $R_1$ remains relatively high across
all three bins (86.47--91.04\%).
These results suggest that lower PPA on smaller
objects is accompanied by more frequent abstention,
although the analysis does not disentangle
localization and abstention errors or isolate
the effect of object size.

\noindent\textbf{Development-seen and unseen queries.}
An object--part category is development-seen
if the exact category pair appears in the
PartCan development split.
The test set contains 333 pairs from 155 seen
categories and 67 pairs from 54 unseen categories.
Table~\ref{tab:supp_seen_unseen} reports PPA
and $R_1$ for six representative configurations.
We estimate unseen-minus-seen differences
using 2,000 bootstrap draws over 577 unique
target-image clusters, with shared resampling
weights across groups and models.
Support examples, predictions, and calibration
parameters remain fixed.
All difference intervals include zero,
but this does not establish equivalence,
particularly given the small unseen subset
and differences in example composition.
Development-unseen does not imply absence
from model pretraining.

\section{Ablation and Robustness Studies}
\label{sec:supp_ablation_and_robustness_studies}

\subsection{Localization and Abstention Components}
\label{sec:supp_localization_abstention}

\begin{table}[!htbp]
\centering
\small
\setlength{\tabcolsep}{7pt}
\renewcommand{\arraystretch}{1.10}
\caption{\textbf{Cross-Pipeline Groundability Gate Comparison.}
Results on PartCan-Matched using Qwen2.5-VL-7B (\%).
$M$ denotes margin-only gating, while $M+D$ additionally
incorporates candidate-level DINO correspondence.
Point predictions are fixed within each pipeline,
and each gate is calibrated independently on the development set.}
\label{tab:supp_pipeline_gate_bridge}
\begin{tabular}{@{}llrrr@{}}
\toprule
\textbf{Pipeline} & \textbf{Gate}
& \textbf{PPA} & \textbf{R1}
& \textbf{Avg-PU} \\
\midrule
POP & $M$     & 18.75 & 87.75 & 53.25 \\
POP & $M{+}D$ & 26.25 & 87.75 & 57.00 \\
PAGER        & $M$     & 27.25 & 89.00 & 58.13 \\
PAGER        & $M{+}D$ & 29.00 & 89.25 & 59.13 \\
\bottomrule
\end{tabular}
\end{table}

We analyze the contributions of localization and abstention
through two complementary comparisons: (1) adding
candidate-level DINO evidence to fixed localization
pipelines, and (2) varying candidate selection and
groundability signals within PAGER.

\noindent\textbf{Cross-pipeline gate comparison.}
We examine whether candidate-level DINO evidence
improves point-or-abstain decisions while keeping the
predicted point fixed within each localization pipeline.
POP uses its original imperative prompt,
LOC-based attention, and point predictions, whereas
PAGER uses its Yes/No prompt, selected VRHs, and
re-ranked points.
For each pipeline, we compare a margin-only gate
($M$) with a combined margin--DINO gate ($M{+}D$).
The latter incorporates the correspondence score
at the selected point. Each gate is calibrated
independently on the development set, and all
conditions use the same matched evaluation episodes,
queries, and support examples.
As shown in Table~\ref{tab:supp_pipeline_gate_bridge},
adding DINO evidence to fixed POP points
increases the observed PPA by 7.50 percentage points
and Avg-PU by 3.75 points, while R1 remains unchanged.
Within PAGER, the combined gate improves Avg-PU
by 1.00 point over margin-only gating.
These results suggest that candidate-level
visual evidence can improve point-or-abstain
decisions without modifying the underlying
candidate points.
However, the individual cross-pipeline gate contrasts
are reported as point estimates without confidence
intervals. Moreover, the two localization pipelines
differ in prompting, attention-head selection,
attention processing, and point selection.
Therefore, their between-pipeline performance
difference cannot be attributed solely to re-ranking.

\noindent\textbf{Within-PAGER component ablation.}
We further isolate the effects of candidate re-ranking
and groundability evidence within the PAGER pipeline.
Table~\ref{tab:supp_s5} compares Top-1 selection
with Top-5 re-ranking, both with and without
abstention, and evaluates three gating strategies
under fixed Top-5 localization.

\begin{table}[!htbp]
\centering
\small
\setlength{\tabcolsep}{4pt}
\renewcommand{\arraystretch}{1.10}
\caption{\textbf{Ablation of PAGER's Localization and Gating Components.}
Results on PartCan-Matched using Qwen2.5-VL-7B (\%).
Top-1 and Top-5 comparisons assess the effect of candidate
re-ranking, while margin-only, DINO-only, and combined
gating use the same Top-5 localization pipeline.}
\label{tab:supp_s5}
\begin{tabular}{@{}lrrrr@{}}
\toprule
\textbf{Candidate selection} & \textbf{Gate}
& \textbf{PPA} & \textbf{R1}
& \textbf{Avg-PU} \\
\midrule
Top-1 & None
& 48.50 & 0.00 & 24.25 \\
Top-5 re-ranking & None
& 49.00 & 0.00 & 24.50 \\
Top-1 & Combined
& 27.75 & 88.75 & 58.25 \\
Top-5 re-ranking & Combined
& 29.00 & 89.25 & 59.13 \\
Top-5 re-ranking & Margin-only
& 27.25 & 89.00 & 58.13 \\
Top-5 re-ranking & DINO-only
& 18.00 & 93.50 & 55.75 \\
\bottomrule
\end{tabular}
\end{table}

\noindent\textbf{Effect of candidate re-ranking.}
Without abstention, Top-5 re-ranking changes PPA
from 48.50\% to 49.00\% on Qwen2.5-VL.
With combined gating, Avg-PU increases from
58.25\% to 59.13\%.
However, the effect on final Avg-PU is not
consistent across backbones: the Top-5 minus
Top-1 differences are +0.875, -0.500, -0.125,
and -0.125 percentage points for Qwen2.5-VL,
Qwen3-VL, Ovis, and Molmo, respectively.
Thus, re-ranking does not consistently improve
the final point-or-abstain performance.

\noindent\textbf{Effect of groundability evidence.}
With Top-5 localization fixed, combined gating
achieves Avg-PU scores of 59.13\%, 61.88\%,
60.38\%, and 62.00\% across Qwen2.5-VL,
Qwen3-VL, Ovis, and Molmo, respectively.
For Qwen2.5-VL, combined gating improves
Avg-PU over margin-only gating by 1.00
percentage point (95\% paired cluster-bootstrap
CI: [-0.943, 2.910] pp), and over DINO-only
gating by 3.375 points
(CI: [1.072, 5.570] pp).
The combined gate therefore improves the
observed performance over either individual
signal on Qwen2.5-VL, although its advantage
over margin-only gating is not statistically
conclusive under the reported confidence interval.

\subsection{Candidate Re-ranking and Prompt Sensitivity}
\label{sec:supp_rerank_prompt}

\begin{table}[!htbp]
\centering
\small
\setlength{\tabcolsep}{9pt}
\renewcommand{\arraystretch}{1.10}
\caption{\textbf{Sensitivity to Candidate Count and Re-Ranking Weight.}
Avg-PU (\%) on PartCan-Matched using Qwen2.5-VL-7B.
The candidate count $K$ and re-ranking weight $\lambda$
are varied independently, with the other parameter
held fixed at its default value.}
\label{tab:supp_s6}
\begin{tabular}{@{}lrrr@{}}
\toprule
\textbf{K} & \textbf{Avg-PU} & \textbf{$\lambda$} & \textbf{Avg-PU} \\
\midrule
1 & 58.25 & 0 & 59.25 \\
2 & 59.13 & 0.075 & 59.25 \\
3 & 59.25 & 0.15 & 59.13 \\
4 & 58.88 & 0.30 & 59.00 \\
5 & 59.13 & — & — \\
\bottomrule
\end{tabular}
\end{table}

\noindent \textbf{Candidate count and re-ranking weight.} We analyze sensitivity to the number of candidates $K$ and the attention weight $\lambda$ using Qwen2.5-VL-7B. 
As shown in Table~\ref{tab:supp_s6}, performance varies within a relatively narrow range across the evaluated settings. The reported configuration of $K=5$ and $\lambda=0.15$ is retained rather than replaced by the highest-performing test configuration.

\noindent\textbf{LOC vs. VRH head selection.}
\label{sec:supp_loc_vrh_comparison}
We compare LOC and VRH attention-head selections
in the ungated PAGER localization pipeline on the
same 400 PG test episodes per backbone.
Within each backbone, the Yes/No prompt,
part-final-subword attention readout,
DINO correspondence, Top-5 candidate extraction,
re-ranking rule, and native attention aggregation
are held fixed; only the selected attention heads change.
All conditions return a point before gating,
so ungated PPA equals point-hit accuracy.

As shown in Table~\ref{tab:supp_loc_vrh},
VRH achieves similar or slightly higher ungated PPA,
with observed differences of 0.00--1.75 percentage points.
All confidence intervals include zero, so these
results do not establish a reliable localization
advantage for VRH.
Head discovery procedures differ across backbones.
In particular, Molmo LOC uses different low- and
high-resolution head lists, whereas VRH applies
three global heads to both streams;
the comparison does not fully control head counts
or discovery procedures.

For the three backbones with available final-gate
comparisons, changing LOC to VRH changes Avg-PU by
$+0.875$, $-0.500$, and $-0.375$ percentage points
for Qwen2.5-VL, Ovis, and Molmo, respectively.
Each head configuration is calibrated independently
on development data.
The corresponding calibrated Qwen3-VL comparison
is not available.
These results do not show a consistent final
point-or-abstain advantage for VRH.

\begin{table}[!htbp]
\centering
\caption{\textbf{LOC versus VRH Head Selection.} Ungated PPA (\%) for LOC and VRH head selections under the PAGER localization pipeline. $\Delta$ denotes VRH minus LOC (percentage points). Intervals are 95\% paired target-image cluster-bootstrap CIs from 5,000 draws on 345 unique PG target images.}
\label{tab:supp_loc_vrh}

\small
\setlength{\tabcolsep}{4pt}
\renewcommand{\arraystretch}{1.10}

\begin{tabular}{@{}lrrrl@{}}
\toprule
\textbf{Backbone}
& \textbf{LOC}
& \textbf{VRH}
& \textbf{$\Delta$}
& \textbf{95\% CI} \\
\midrule
Qwen2.5-VL & 48.50 & 49.00 & $+0.50$ & $[-2.74, 3.81]$ \\
Qwen3-VL   & 51.75 & 52.00 & $+0.25$ & $[-2.54, 3.05]$ \\
Ovis2.5    & 49.00 & 50.75 & $+1.75$ & $[-1.53, 5.10]$ \\
Molmo      & 55.50 & 55.50 & $0.00$  & $[-3.11, 3.03]$ \\
\bottomrule
\end{tabular}
\end{table}

\begin{table}[!htbp]
\centering
\small
\setlength{\tabcolsep}{5pt}
\renewcommand{\arraystretch}{1.10}
\caption{\textbf{Candidate Re-Ranking Error Decomposition.}
Results on PG test episodes ($N=400$ per backbone).
``Fixed'' and ``Broken'' denote wrong-to-correct and
correct-to-wrong transitions from Top-1 selection to re-ranking,
respectively.
``Available'' counts episodes with at least one correct
Top-5 candidate, while ``Missed'' counts such episodes
in which re-ranking selects an incorrect point.}
\label{tab:supp_rerank_errors}
\begin{tabular}{@{}lrrrr@{}}
\toprule
\textbf{Backbone} & \textbf{Fixed} & \textbf{Broken} & \textbf{Available} & \textbf{Missed} \\
\midrule
Qwen2.5-VL & 16 & 14 & 261 & 65 \\
Qwen3-VL & 17 & 13 & 272 & 64 \\
Ovis2.5 & 18 & 16 & 270 & 67 \\
Molmo & 9 & 19 & 290 & 68 \\
\bottomrule
\end{tabular}
\end{table}

\noindent\textbf{Candidate-level error decomposition.}
To distinguish candidate availability from
re-ranking quality, we compare the Top-1 and
re-ranked points on the 400 PG test episodes
per backbone.
Ground-truth masks are used only to score fixed
predictions and candidate sets, not to select
points at inference time.

As shown in Table~\ref{tab:supp_rerank_errors},
the net change in ungated PPA is
$+0.50$, $+1.00$, $+0.50$, and $-2.50$
percentage points for Qwen2.5-VL, Qwen3-VL,
Ovis, and Molmo, respectively.
Even when a correct candidate exists in the
Top-5 set, re-ranking fails to select it
in 64--68 cases per backbone.
These results indicate that candidate availability
alone does not guarantee correct localization
and that re-ranking remains a source of
localization error.

\begin{table}[!htbp]
\centering
\small
\setlength{\tabcolsep}{6pt}
\renewcommand{\arraystretch}{1.10}
\caption{
\textbf{Effect of prompt formulation.}
Comparison of the Yes/No and POP-style
imperative prompts within the same
Qwen2.5-VL-7B PAGER pipeline on PartCan-Matched.
Each prompt is calibrated independently
on the development set.
All performance metrics are reported in
percentages.
P-FR denotes the percentage of PG examples
for which the final prediction is \texttt{None}.
}
\label{tab:supp_prompt_ablation}
\begin{tabular}{@{}lrr@{}}
\toprule
\textbf{Metric}
& \textbf{POP prompt}
& \textbf{Yes/No prompt} \\
\midrule
Ungated PPA & 49.50 & 49.00 \\
PPA         & 26.25 & 29.00 \\
$R_0$       & 100.00 & 99.75 \\
$R_1$       & 87.00 & 89.25 \\
Avg-PU      & 56.63 & 59.13 \\
P-FR          & 59.75 & 53.75 \\
\midrule
Threshold $\tau$ & 1.045280 & 0.813374 \\
\bottomrule
\end{tabular}
\end{table}

\noindent\textbf{Prompt formulation.}
We compare the groundability-oriented Yes/No
prompt with POP's imperative prompt:
\begin{quote}
\small
For the \{object\}, point to its \{part\}
\end{quote}
Both conditions use the same Qwen2.5-VL-7B
PAGER pipeline, with independent development-set
calibration under the 10\% PU false-acceptance
budget.
As shown in Table~\ref{tab:supp_prompt_ablation},
the two prompts achieve similar ungated PPA,
but the Yes/No prompt improves Avg-PU from
56.63\% to 59.13\% after gating
($+2.50$ pp; 95\% CI: [0.26, 4.63] pp).

\noindent\textbf{Bootstrap procedure.}
We group the 400 matched test triplets into
183 connected clusters based on shared PG,
OU, or PU target images.
We resample these clusters with replacement
for 100,000 paired bootstrap draws
(seed 20261117), using shared cluster weights
across prompt conditions and the corresponding
resampled episode counts as denominators.
We report 95\% percentile confidence intervals
for the Yes/No-minus-POP difference in Avg-PU,
computed over PG and PU episodes.
Support examples, predictions, and development
calibrators remain fixed.
This post hoc comparison uses no
multiple-comparison adjustment.

\subsection{Calibration and Threshold Sensitivity}

\begin{table}[!htbp]
\centering
\small
\setlength{\tabcolsep}{8pt}
\renewcommand{\arraystretch}{1.10}
\caption{
\textbf{Groundability threshold sensitivity.}
Test performance (\%) of PAGER with
Qwen2.5-VL-7B under different development-set
PU false-acceptance budgets.
The 10\% budget corresponds to the main
evaluation setting.
P-FR denotes the percentage of PG examples
for which the final prediction is \texttt{None}.
}
\label{tab:supp_s7}
\begin{tabular}{@{}lrrr@{}}
\toprule
\textbf{Dev PU budget} &
\textbf{PPA} &
$\boldsymbol{R_1}$ &
\textbf{P-FR} \\
\midrule
5\%  & 21.25 & 93.50 & 67.50 \\
10\% & 29.00 & 89.25 & 53.75 \\
20\% & 35.50 & 80.00 & 41.25 \\
\bottomrule
\end{tabular}
\end{table}

\noindent\textbf{Threshold sensitivity.}
We examine the effect of varying the
development-set PU false-acceptance budget
while keeping the localization outputs and
normalization statistics fixed. For each
budget, the acceptance threshold is
calibrated on development PU examples
and applied to the test set without
recalibration.
As shown in Table~\ref{tab:supp_s7},
a stricter threshold increases PU rejection
but also increases false rejection of
groundable parts. Relaxing the threshold
improves PPA at the expense of $R_1$.
The 10\% budget is the predefined main
operating point rather than a threshold
selected using test performance.

\noindent\textbf{Calibration-subset stability.}
We sample 25\%, 50\%, and 75\% of connected
development components without replacement,
preserving complete PG--PU pairs and
shared-image connections.
Each fraction is sampled 200 times using
the same schedule across backbones.
For each draw, normalization statistics
and the 10\% PU false-acceptance threshold
are re-estimated and evaluated on the
fixed test set.

As shown in Table~\ref{tab:supp_calibration_stability},
the standard deviation of test Avg-PU ranges
from 0.14 to 0.34 percentage points.
This indicates limited sensitivity to
calibration-subset selection within the
available development pool, rather than
robustness to domain shift.

\begin{table}[!htbp]
\centering
\small
\setlength{\tabcolsep}{2pt}
\renewcommand{\arraystretch}{1.10}
\caption{
\textbf{Calibration-subset stability.}
Mean $\pm$ standard deviation of test Avg-PU (\%)
over 200 development-subset draws.
Sampling fractions refer to connected components
rather than exact episode counts.
Full Dev denotes calibration on the entire
development set.
}
\label{tab:supp_calibration_stability}
\begin{tabular}{@{}lrrrr@{}}
\toprule
\textbf{Backbone} &
\textbf{25\%} &
\textbf{50\%} &
\textbf{75\%} &
\textbf{Full Dev} \\
\midrule
Qwen2.5-VL &
$58.72\mathord{\pm}0.33$ &
$58.79\mathord{\pm}0.34$ &
$58.94\mathord{\pm}0.27$ &
59.13 \\
Qwen3-VL &
$61.75\mathord{\pm}0.29$ &
$61.72\mathord{\pm}0.27$ &
$61.81\mathord{\pm}0.27$ &
61.88 \\
Ovis2.5 &
$60.40\mathord{\pm}0.20$ &
$60.46\mathord{\pm}0.14$ &
$60.41\mathord{\pm}0.14$ &
60.38 \\
Molmo &
$61.79\mathord{\pm}0.28$ &
$61.92\mathord{\pm}0.24$ &
$62.03\mathord{\pm}0.17$ &
62.00 \\
\bottomrule
\end{tabular}
\end{table}

\subsection{Support Image Sensitivity}
\begin{table}[!htbp]
\centering
\small
\setlength{\tabcolsep}{10pt}
\renewcommand{\arraystretch}{1.10}
\caption{\textbf{Support-Image Sensitivity.}
Results for PAGER with Qwen2.5-VL-7B on 51 matched
triplets (\%).
Original and alternative support examples are evaluated
using the same development-set calibration parameters.}
\label{tab:supp_s8}
\begin{tabular}{@{}lrrr@{}}
\toprule
\textbf{Support} & \textbf{PPA} & \textbf{R1} & \textbf{Avg-PU} \\
\midrule
Original & 33.33 & 88.24 & 60.78 \\
Alternative & 29.41 & 84.31 & 56.86 \\
\bottomrule
\end{tabular}
\end{table}

We evaluate support-image sensitivity on the subset of 51 PartCan-Matched test triplets for which an alternative verified support example is available.
The original development-set calibration parameters are kept fixed, and only the support example is replaced.
As shown in Table~\ref{tab:supp_s8}, replacing the support example decreases Avg-PU by 3.92 percentage points, with a 95\% confidence interval of [-12.22, 5.32] percentage points for the difference.
This analysis suggests that support selection can affect performance, although the confidence interval includes zero. The experiment is limited to 51 triplets with available alternative support examples and does not establish robustness across the full benchmark.

\subsection{Statistical Significance and Computational Cost}

\begin{table}[!htbp]
\centering
\small
\setlength{\tabcolsep}{8pt}
\renewcommand{\arraystretch}{1.10}
\caption{\textbf{Paired Performance Comparison with POP + Margin Gate.} Paired differences between PAGER and POP + Margin Gate on PartCan-Matched, in percentage points. Intervals are 95\% paired cluster-bootstrap percentile intervals; no multiple-comparison adjustment is applied.}
\label{tab:supp_main_paired_ci}
\begin{tabular}{@{}lrr@{}}
\toprule
\textbf{Metric} & \textbf{Difference} & \textbf{95\% CI} \\
\midrule
PPA & $+10.25$ & $[+5.64,+14.79]$ \\
R0 & $-0.25$ & $[-0.80,0.00]$ \\
R1 & $+1.50$ & $[-1.76,+4.89]$ \\
Avg-PU & $+5.875$ & $[+3.04,+8.68]$ \\
\bottomrule
\end{tabular}
\end{table}

\noindent\textbf{Paired comparison with POP + Margin Gate.}
We compare PAGER (Qwen2.5-VL) with
POP + Margin Gate on the 400 matched test
triplets using the connected target-image
clustering procedure in
Sec.~\ref{sec:supp_rerank_prompt}.
We compute 95\% percentile confidence
intervals from 100,000 paired bootstrap draws,
with support examples, predictions, and
development calibrators fixed.
As shown in Table~\ref{tab:supp_main_paired_ci},
the intervals for PPA and Avg-PU exclude zero,
whereas the $R_1$ interval includes zero.
These results support improvements in positive
pointing and combined point-or-abstain
performance, but do not establish superior
PU rejection alone.
This post hoc comparison uses no
multiple-comparison adjustment.

\begin{table}[!htbp]
\centering
\small
\setlength{\tabcolsep}{3pt}
\renewcommand{\arraystretch}{1.10}
\caption{
\textbf{Inference latency and GPU memory usage.}
Mean inference latency (ms/episode) and peak
allocated GPU memory (GiB), including resident
models, measured on 30 fixed development inputs.
}
\label{tab:supp_inference_cost}
\begin{tabular}{@{}lrrr@{}}
\toprule
\textbf{Method} & \shortstack{\textbf{No cache}} & \shortstack{\textbf{CPU-cached}\\\textbf{support}} & \shortstack{\textbf{Peak GPU}\\\textbf{memory (GiB)}} \\
\midrule
  POP & 292.03 & 244.52 & 17.00 \\
POP + Margin Gate & 291.88 & 243.77 & 17.00 \\
PAGER & 267.45 & 220.18 & 16.65 \\
\bottomrule
\end{tabular}
\end{table}

\noindent\textbf{Implementation-level inference cost.}
We profile the Qwen2.5-VL-7B and DINOv3 ViT-L/16
implementations on an NVIDIA H100 PCIe 80GB GPU
using 30 fixed development inputs with batch size one.
Each method and cache setting uses three untimed
warm-up calls and three timed repetitions per input
(90 timed calls).
Model loading is excluded, and stage boundaries
are CUDA-synchronized.
In the support-cache setting, precomputed support
features are stored on the CPU, with host-to-device
transfer included in the timing.

As shown in Table~\ref{tab:supp_inference_cost},
PAGER achieves lower measured latency and comparable
GPU memory usage to POP, while candidate generation,
re-ranking, and gating together take approximately
1.84 ms per episode.
These measurements reflect implementation-level
costs rather than isolated algorithmic overhead,
as preprocessing and attention extraction differ
across implementations.

\section{Additional Qualitative Results}
\label{sec:additional_qualitative_results}

\begin{figure*}[!tp]
    \centering

    \includegraphics[width=0.96\textwidth,height=0.344\textheight,keepaspectratio]{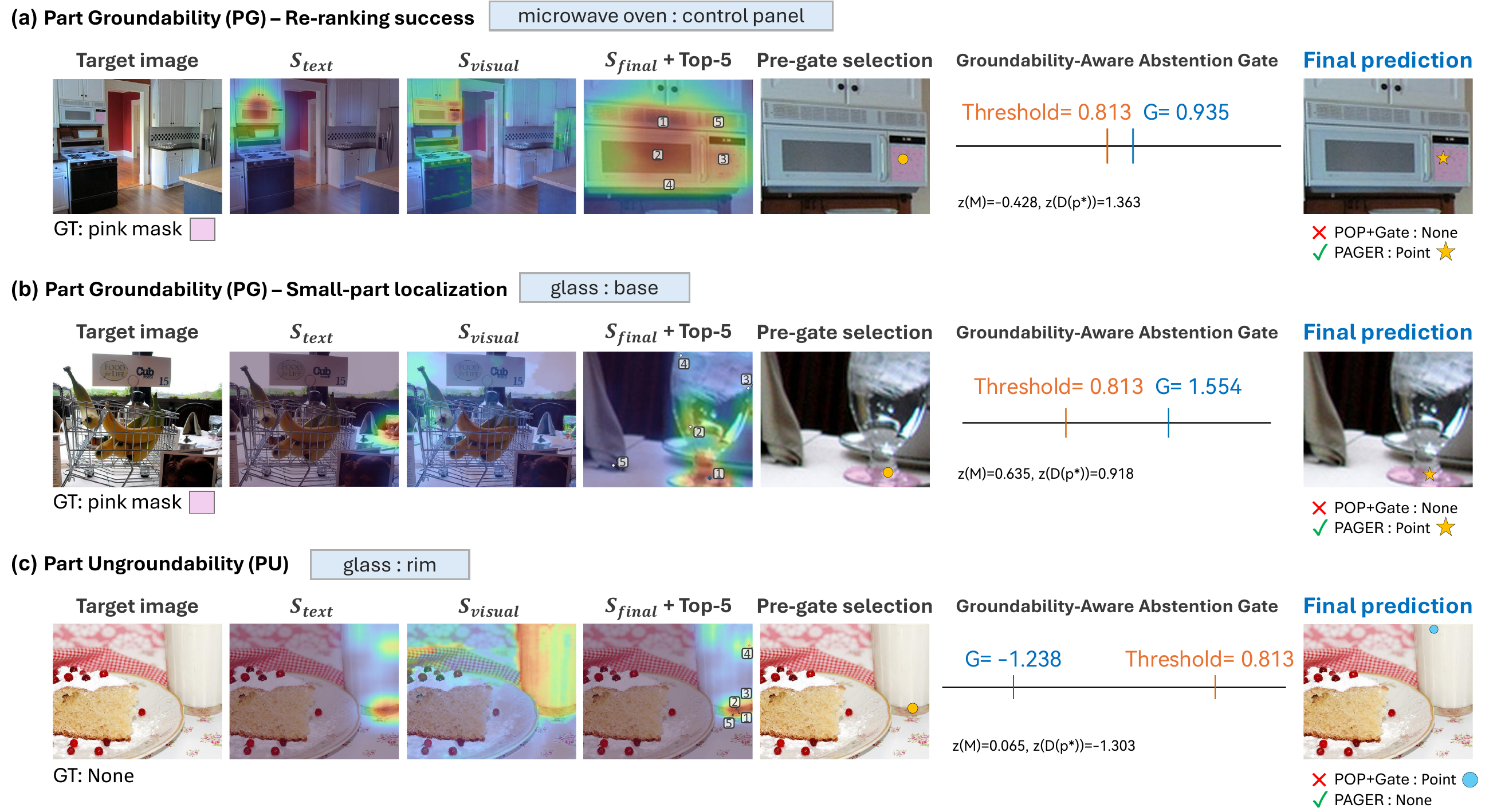}
    \caption{
        \textbf{Qualitative results for PAGER with Qwen2.5-VL-7B.}
        (a) Re-ranking corrects the initial Top-1 localization
        for a microwave oven's control panel.
        (b) PAGER correctly localizes a glass base.
        (c) PAGER abstains when the queried glass rim
        is not visually groundable.
        The final predictions are compared with
        POP + Margin Gate using the same backbone.
    }
    \label{fig:supp_qwen_qualitative}

    \medskip

    \includegraphics[width=0.96\textwidth,height=0.344\textheight,keepaspectratio]{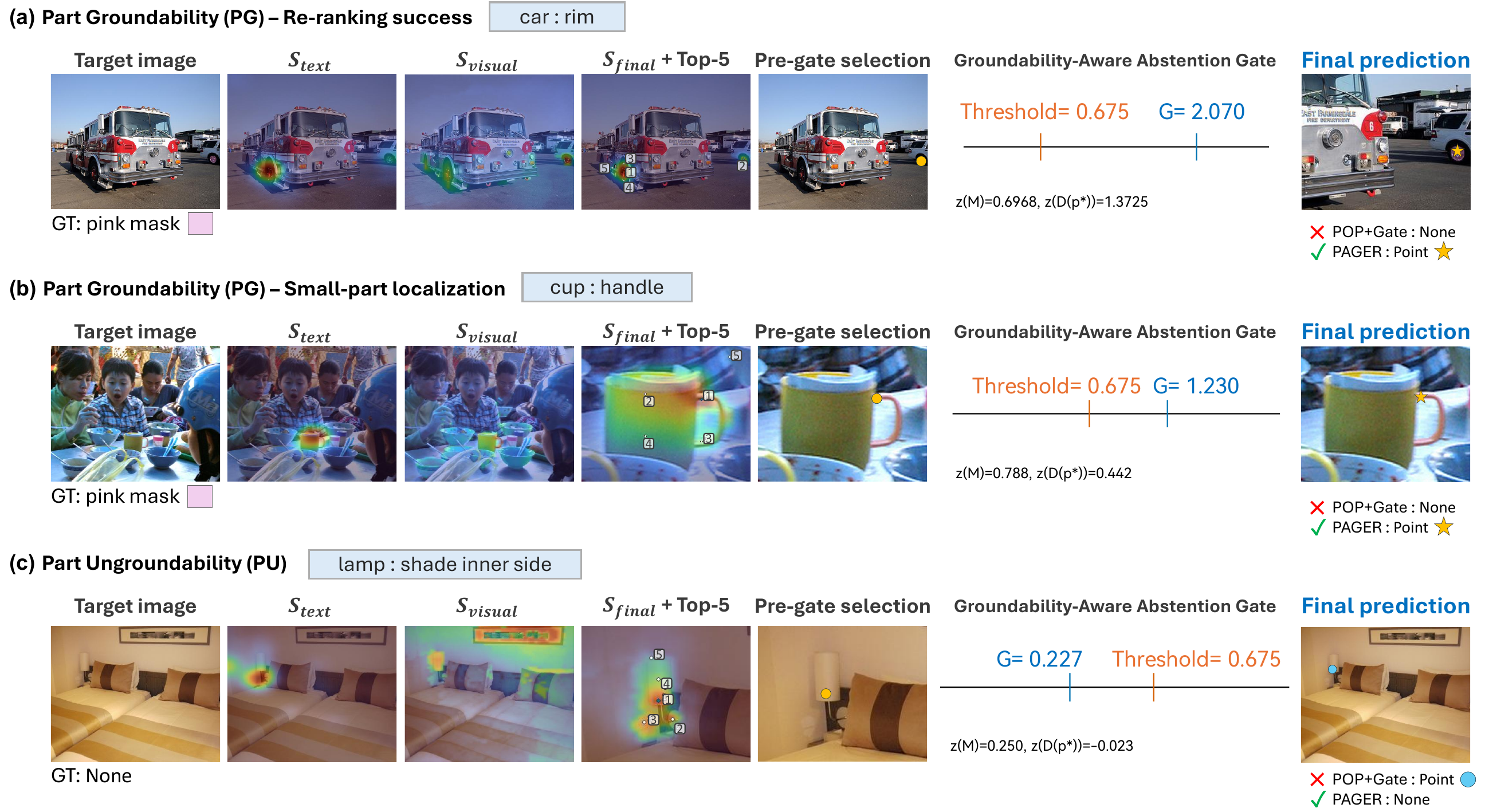}
    \caption{
        \textbf{Qualitative results for PAGER with Molmo-7B-D.}
        (a) Re-ranking corrects the initial Top-1 localization
        for a car rim.
        (b) PAGER correctly localizes a cup handle.
        (c) PAGER abstains when the queried inner side
        of a lamp shade is not visually groundable.
        Final predictions are compared with the
        Molmo-based POP + Margin Gate extension.
    }
    \label{fig:supp_molmo_qualitative}

\end{figure*}

\noindent\textbf{Qualitative results across backbones.}
Figures~\ref{fig:supp_qwen_qualitative}
and~\ref{fig:supp_molmo_qualitative}
present qualitative examples for
Qwen2.5-VL-7B and Molmo-7B-D,
respectively. For each backbone, we illustrate three
types of successful predictions:
(a) candidate re-ranking that corrects
an initially incorrect Top-1 point,
(b) accurate localization of a small
or challenging part, and
(c) correct abstention when the queried
part is not visually groundable. We visualize the text-based attention map,
visual correspondence map, Top-5 candidates,
pre-gate selected point, groundability score,
and final prediction. The final decisions
are compared with the corresponding
POP + Margin Gate baseline.

\section{SAMTok Negative-Supervision Study}
\label{sec:supp_negative_supervision_study}

We provide the data construction, fine-tuning,
sampling, and evaluation details of the SAMTok
negative-supervision experiment reported in
Table~4 of the main paper.

\subsection{Data Splits and Leakage Prevention}

\begin{table}[!htbp]
\centering
\small
\setlength{\tabcolsep}{7pt}
\renewcommand{\arraystretch}{1.10}
\caption{\textbf{SAMTok Fine-Tuning Dataset Composition.}
Number of examples by split and groundability condition.
T2, T3, and T4 denote independently fine-tuned configurations
using PG+OU, PG+PU, and PG+OU+PU supervision, respectively.
The validation and matched test sets are shared across
all configurations.}
\label{tab:supp_samtok_data}
\begin{tabular}{@{}lrrrr@{}}
\toprule
\textbf{Split} &
\textbf{PG} &
\textbf{OU} &
\textbf{PU} &
\textbf{Total} \\
\midrule
T2 Train & 852 & 1,115 & -- & 1,967 \\
T3 Train & 852 & -- & 1,115 & 1,967 \\
T4 Train & 852 & 557 & 558 & 1,967 \\
\midrule
Validation & 126 & 126 & 126 & 378 \\
Matched Test & 400 & 400 & 400 & 1,200 \\
\bottomrule
\end{tabular}
\end{table}

\noindent\textbf{Training data.}
We construct three fine-tuning datasets:
PG+OU (T2), PG+PU (T3), and PG+OU+PU (T4).
As shown in Table~\ref{tab:supp_samtok_data},
each condition contains 852 PG and 1,115
negative examples, with shared validation
and test sets.
Training examples are drawn from development
and human-verified annotation pools, with
additional OU negatives selected using
explicit object-absence metadata from
the PACO training split.
The PU training pool comprises 827 existing
and 288 additional human-verified negatives.

\noindent\textbf{Data separation.}
We check for exact image-file duplication
using SHA-256 hashes of the image bytes.
No byte-identical images are found across
training, validation, and protected test
target and support sets.
We also verify that no identical query--image
combination receives conflicting labels.

\subsection{Fine-tuning and Sampling Protocol}

\begin{table}[!htbp]
\centering
\small
\setlength{\tabcolsep}{9pt}
\renewcommand{\arraystretch}{1.10}
\caption{\textbf{SAMTok Fine-Tuning Hyperparameters.}
All three fine-tuned configurations (T2, T3, and T4)
share the same optimization and LoRA settings.}
\label{tab:supp_samtok_training}
\begin{tabular}{@{}ll@{}}
\toprule
\textbf{Setting} & \textbf{Value} \\
\midrule
LoRA rank / alpha & 16 / 32 \\
LoRA dropout & 0.05 \\
Trainable parameters & 43,646,976 \\
Optimizer & AdamW \\
Learning rate & $1\times10^{-5}$ \\
Weight decay & 0.01 \\
LR schedule & 21-step warmup + linear decay \\
Optimizer updates & 419 \\
Micro-batch size & 1 \\
Gradient accumulation & 16 \\
Effective batch size & 16 \\
Precision / attention & BF16 / SDPA \\
Gradient clipping & 1.0 \\
Random seed & 20261112 \\
Selected checkpoint & Update 419 \\
\bottomrule
\end{tabular}
\end{table}

\noindent\textbf{Model and optimization.}
All variants are initialized independently
from the same pretrained
\texttt{zhouyik/Qwen3-VL-8B-SAMTok}
checkpoint and identical initial LoRA weights.
We retain the official mask tokenizer,
codebook, and decoder, and implement
fine-tuning using Hugging Face Transformers
and PEFT.
LoRA is applied to the language transformer's
attention and MLP projections, while the
remaining model parameters are frozen.
The shared hyperparameters are summarized
in Table~\ref{tab:supp_samtok_training}.

\noindent\textbf{Controlled sampling.}
Each condition performs 419 optimizer updates
with eight PG and eight negative sample
exposures per update.
Positive sample identities and order,
negative query order, and per-position
random seeds are matched across conditions.
T4 uses an overall PG:OU:PU exposure ratio
of 2:1:1.
Equal sample exposure does not imply equal
token-level loss contributions because loss
is averaged over assistant response tokens.

\flushcolsend
\clearpage
\raggedcolsend
\raggedbottom
\raggedend
\subsection{Supervision Targets and Inference}

\noindent\textbf{Prompt and supervision targets.}
All conditions, including the pretrained T0
baseline, use the same prompt:
\begin{quote}
\small
For the \{object\}, point to its \{part\}

Segment only the requested part. If it
cannot be visually located, answer
\texttt{No target.} Otherwise output its
segmentation mask.
\end{quote}
Positive masks are encoded into two mask codes
using the official SAMTok tokenizer.
Negative examples use \texttt{No target.}
as the supervision target.
Loss is applied only to assistant response
tokens and the end-of-turn token.

\noindent\textbf{Inference and output conversion.}
We use greedy decoding with a maximum of
128 new tokens.
Decoded masks are resized to the original
image resolution using bilinear interpolation
and binarized at 0.5.
Multiple valid masks are combined by union.
Non-empty masks are converted to points
following Sec.~\ref{sec:supp_baseline_implementation}.
Explicit no-target responses and valid empty
masks are mapped to \texttt{None}, whereas
malformed outputs are counted as invalid.
No additional calibrated gate is used.

\subsection{Evaluation and Supervision Effects}

\noindent\textbf{Checkpoint selection.}
All fine-tuned conditions use the final
checkpoint at update 419.
Validation results are used only for
diagnostics, and test labels are not used
for model selection.

\newpage
\begin{table}[!htbp]
\centering
\small
\setlength{\tabcolsep}{8pt}
\renewcommand{\arraystretch}{1.10}
\caption{\textbf{Paired Effects of Negative Supervision.} Paired performance differences between SAMTok T3 (PG+PU) and T2 (PG+OU) on PartCan-Matched, in percentage points. Intervals are 95\% paired image-cluster bootstrap confidence intervals with 5,000 resamples.}
\label{tab:supp_samtok_supervision_ci}
\begin{tabular}{@{}lrr@{}}
\toprule
\textbf{Metric} & \textbf{T3--T2} &
\textbf{95\% CI} \\
\midrule
PPA & $-9.75$ & $[-12.90,-6.71]$ \\
$R_1$ & $+66.25$ & $[61.36,70.98]$ \\
Avg-PU & $+28.25$ & $[25.36,31.09]$ \\
\bottomrule
\end{tabular}
\end{table}

\looseness=1
\noindent\textbf{Negative-supervision effects.}
Table~\ref{tab:supp_samtok_supervision_ci}
reports paired differences between
T3 (PG+PU) and T2 (PG+OU) using 5,000
image-cluster bootstrap draws.
PU supervision improves $R_1$ and Avg-PU
by 66.25 and 28.25 percentage points,
respectively, while reducing PPA by
9.75 points.
All three confidence intervals exclude zero,
highlighting the trade-off between PU
rejection and \mbox{positive localization.}

\looseness=1
\noindent\textbf{Limitations.}
The experiment uses a single training seed
and does not include a positive-only
fine-tuning condition.
Although sampling and optimization settings
are controlled, the negative image
distributions differ across supervision
conditions.
The comparison therefore does not isolate
negative type independently of image content,
and the bootstrap intervals do not capture
\mbox{training-seed variability.}

\end{document}